\documentclass[10pt,twocolumn,letterpaper]{article}

\usepackage[pagenumbers]{cvpr} % To force page numbers, e.g. for an arXiv version

\DeclareMathOperator*{\argmax}{arg\,max}

\newcommand{\stopact}{\textsc{stop}\xspace}
\usepackage{xcolor}
\usepackage{colortbl}
\usepackage{adjustbox}
\definecolor{oursrow}{HTML}{E8F0FE}
\usepackage{algorithm}
\usepackage{algpseudocode}
\AtEndPreamble{%
  \crefname{algorithm}{Alg.}{Algs.}%
  \Crefname{algorithm}{Algorithm}{Algorithms}%
}

\makeatletter
\newcommand\compactparagraph{\@startsection{paragraph}{4}{\z@}{5pt}{-0.5em}{\normalfont\normalsize\bfseries}}
\makeatother

\definecolor{cvprblue}{rgb}{0.21,0.49,0.74}
\usepackage[pagebackref,breaklinks,colorlinks,allcolors=cvprblue]{hyperref}

\def\confName{CVPR}
\def\confYear{2027}

\title{Policy Forcing: Learning KV Cache Masking Policy for AR Video Generation}
\author{
Jaa-Yeon Lee$^{1}$ \quad Jong Chul Ye$^{\dagger \, 1}$ \\
$^1$Kim Jaechul Graduate School of AI, KAIST \\
{\tt\small \{jaayeon, jong.ye\}@kaist.ac.kr}\\
$^\dagger $\small Corresponding author \\
{\small \url{https://jaayeon.github.io/PolicyForcing/}}}

\begin{document}
% Teaser across both columns under the title: teaser_contact_sheets/drafts/figures_teaser_v10.pptx (user-edited v9_fit)
% (v8 made shorter: frames cropped to 2.1:1, left panel scaled to match; MemRoPE / Existing Cache Policy
% labels; PowerPoint PDF with the deck's images at native resolution). Negative \vspace tightens the space around it.
\twocolumn[{%
\renewcommand\twocolumn[1][]{#1}%
\maketitle
% \vspace{-12pt}
\begin{center}
  \centering
  \captionsetup{type=figure}
  \includegraphics[width=\textwidth]{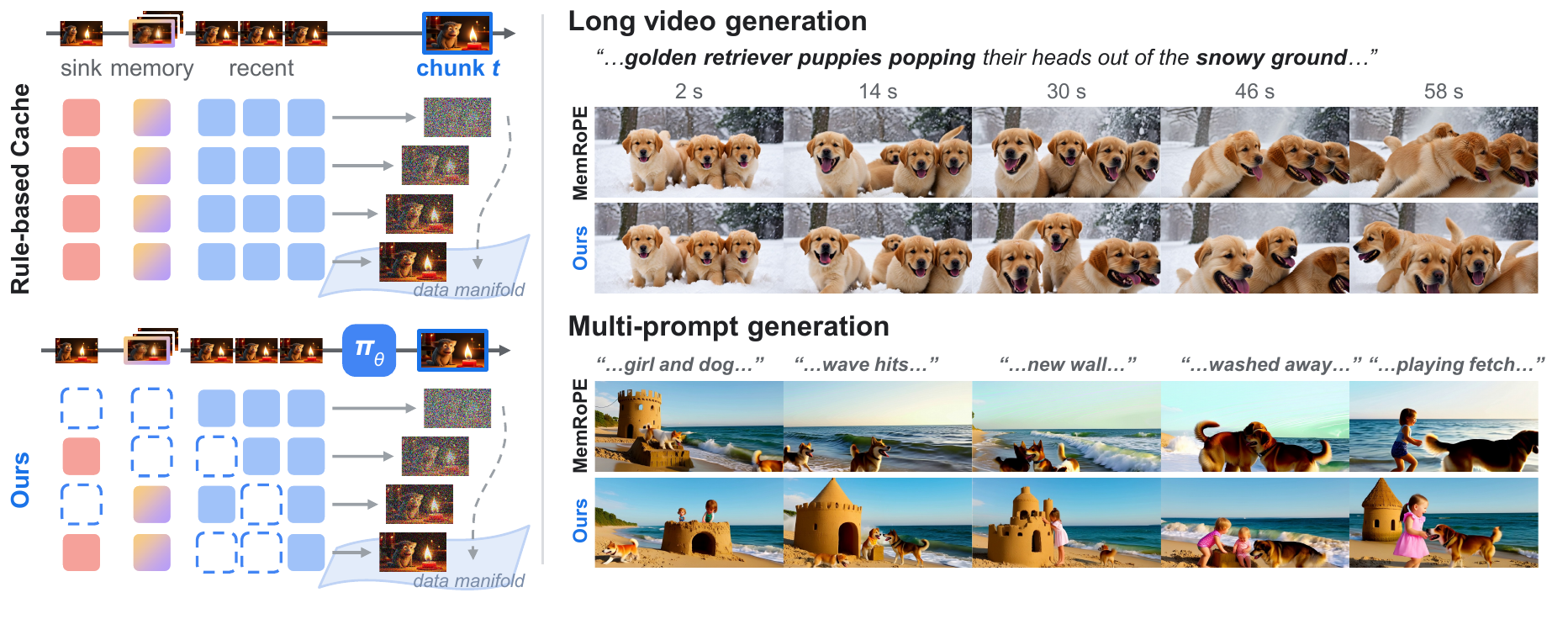}
  \vspace{-10pt}
  \captionof{figure}{
    (Left) Unlike rule-based caches, our policy $\pi_\theta$ adaptively masks cache entries at each denoising step.
(Right) Combined with a rule-based cache (e.g., MemRoPE), it improves long video quality and prompt adherence in multi-prompt generation.}

  \label{fig:teaser}
\end{center}%
}]
%%%%%%%%%%%%%%%%%%%%%%%%%%%%%%%%%%%%%%%%%%%%%%%%%%%%%%%%%%%%%%%%%%%%%%%%%%%
%% Abstract
%%%%%%%%%%%%%%%%%%%%%%%%%%%%%%%%%%%%%%%%%%%%%%%%%%%%%%%%%%%%%%%%%%%%%%%%%%%
\begin{abstract}

Existing forcing strategies mitigate drift in autoregressive video diffusion models by retaining selected historical key–value (KV) cache entries. However, such rule-based retention can restrict dynamic scene evolution, introduce visual artifacts, and propagate errors under prompt changes. These limitations arise from failing to distinguish useful from conflicting history and account for its varying utility across denoising steps and prompt changes.
To address these limitations, here we present a framework, \textbf{Policy Forcing},  which learns a lightweight policy that selectively masks cached frames from a frozen generator's attention at each denoising step. Since each cache entry's utility depends on which others remain, a single video-level reward provides insufficient supervision for individual masking decisions. We thus formulate cache masking as a Markov decision process (MDP) that sequentially drops cached frames using counterfactual comparisons under shared conditions. We show that our policy improves temporal consistency and visual quality in minute-long videos, transfers to other generators without retraining, and composes with a separate task-specific policy for multi-prompt generation.
\end{abstract}

% ---------------------------------------------------------------------------
% Overview figure: teaser_contact_sheets/drafts/figure_method_v29_fit.pptx (slide 3 of figure_method_v28_color_V4.pptx; PowerPoint PDF, frames at full resolution).
\begin{figure*}[t!]
  \centering
  \includegraphics[width=\linewidth]{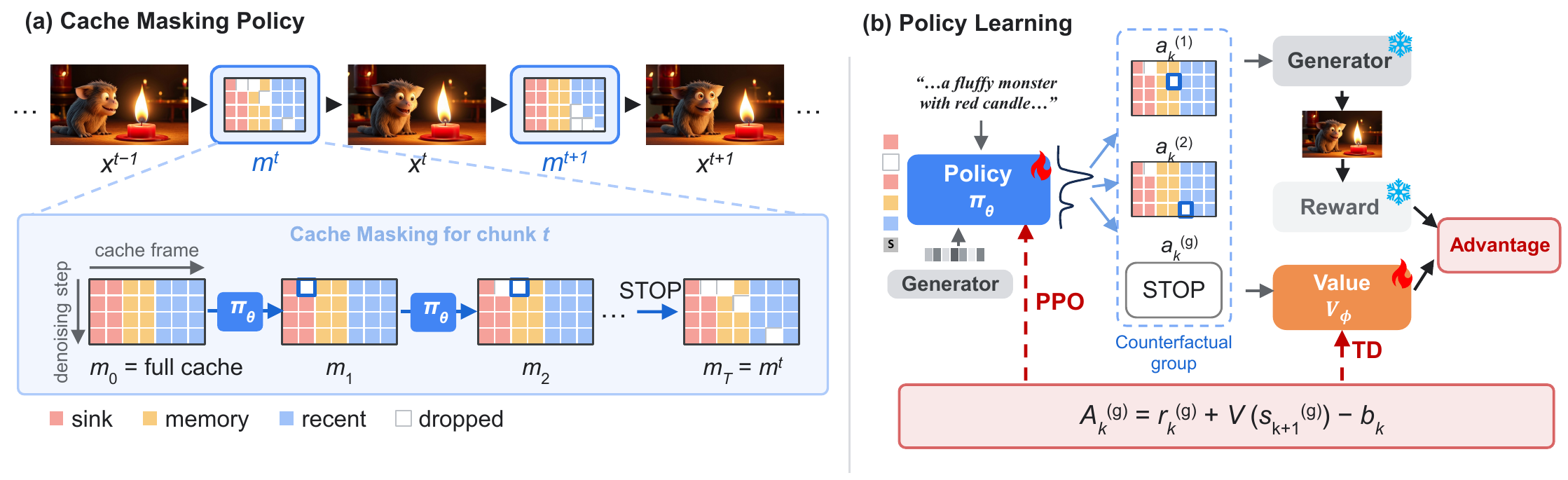}
  \caption{\textbf{Overview of Cache Masking Policy and Training.}
    (a) Before each chunk $t$ is generated, the policy $\pi_\theta$ builds the mask $m^t$ over the KV cache by dropping one entry at a time until \stopact.
    (b) During training, the policy samples a counterfactual group of actions at a state $s_k$.
    Each sampled drop is scored by the reward model, and
    its reward and the value $V_\phi$ of the next state form the advantage (\cref{eq:advantage}), which updates $\pi_\theta$ by PPO and $V_\phi$ by TD learning.}
    \vspace{-15pt}
  \label{fig:method}
\end{figure*}

%%%%%%%%%%%%%%%%%%%%%%%%%%%%%%%%%%%%%%%%%%%%%%%%%%%%%%%%%%%%%%%%%%%%%%%%%%%
%% 1. Introduction
%%%%%%%%%%%%%%%%%%%%%%%%%%%%%%%%%%%%%%%%%%%%%%%%%%%%%%%%%%%%%%%%%%%%%%%%%%%
\section{Introduction}
\label{sec:intro}

% [P1] Motivation & problem statement
Autoregressive (AR) video diffusion models~\cite{yin2025causvid,huang2025selfforcing,zhu2026causalforcing,lu2026raven} generate videos chunk by chunk, conditioning each chunk on a key--value (KV) cache of previously generated frames.
To extend models trained on short clips to minute-long video generation, recent approaches have explored long-rollout and long-context training~\cite{cui2025selfforcingpp,liu2025rollingforcing,yang2025longlive,chen2026contextforcing} and training-free cache designs such as bounded RoPE and memory tokens~\cite{yesiltepe2025infinityrope,kim2026memrope}.
These advances have also enabled multi-prompt generation, where the text prompt changes during generation~\cite{yang2025longlive,yesiltepe2025infinityrope,ji2025memflow}.
In both settings, the KV cache plays a crucial role in determining how past content influences future generation.
However, errors in generated frames can propagate through the cache and accumulate over time~\cite{cui2025selfforcingpp,liu2025rollingforcing}, while cached content associated with a previous prompt can interfere with adaptation to a new one~\cite{yang2025longlive}.
These challenges motivate selective use of historical information rather than indiscriminate reliance on the cached context.

Existing cache management strategies, however, do not explicitly optimize which historical information should be retained or suppressed to improve generation quality.
Training-free methods~\cite{yesiltepe2025infinityrope,yi2025deepforcing,kim2026memrope,li2026rollingsink,zhao2026relaxforcing} typically employ predefined rules, such as attention sinks, sliding windows, and memory tokens, without explicitly adapting cache selection to the current generation context.
Learning-based methods~\cite{mao2026packforcing,chen2026pafukv,wu2026pacc} instead learn to compress or preserve information from the full history.
By using the full cache as a reference, these approaches primarily aim to retain historical information rather than explicitly evaluate whether excluding certain cached entries could improve the generated video.

% [P2] Denoising-step-dependent cache utility
Importantly, useful historical information requires considering both the current generation context and the denoising step at which it is used.
Although the KV cache conditions the denoiser throughout generation, the utility of individual cached frames may vary across noise levels, as diffusion models establish coarse semantics and layout early and refine details later~\cite{choi2022p2,balaji2022ediffi}.
Prior studies on text-to-image generation show that text conditioning and classifier-free guidance (CFG)~\cite{ho2022cfg} can be reduced or disabled at later denoising steps without degrading image quality~\cite{castillo2023adaptiveguidance,zhang2024tgate}, and that scheduling guidance across steps can improve generation~\cite{wang2024cfgschedulers,sadat2024cads}.
Despite these observations, AR video diffusion models typically expose the same cached frames to every denoising step, without explicitly accounting for their step-dependent utility.
Motivated by this, we propose to learn a lightweight, task-specific cache masking policy that selects which cached frames to exclude from attention at each denoising step.
The policy operates before each chunk is generated and leaves the pretrained generator frozen.

% [P3] Difficulty: credit assignment
In particula,  we train the policy using reinforcement learning (RL) with video reward models~\cite{liu2025videoalign} without ground-truth masks. 
However, a single video-level reward provides limited supervision for identifying which cached frames to drop at which denoising steps. 
Since the reward reflects the combined effects of all masking decisions, it is difficult to attribute improvements or degradations to individual drops.
Moreover, cached frames often contain redundant information, making their contributions interdependent. 
Dropping one frame may have little effect, whereas dropping it alongside others may substantially change the generated video. 
These dependencies further complicate credit assignment to individual masking decisions.

% [P4] Our approach: MDP for credit assignment, targeting two tasks
We therefore formulate cache masking as a Markov decision process (MDP) for credit assignment.
Starting from the full cache, each action either drops one cached frame at a particular denoising step or terminates the episode (\stopact). 
This decomposes combinatorial mask selection into sequential decisions, where each action is conditioned on previous drops to account for dependencies among cached frames.
To assign credit to individual actions, we construct counterfactual groups that evaluate candidate drops and \stopact from the same KV cache under identical generation noise.
By comparing each candidate with \stopact, we measure the change in video quality attributable to a single drop under the current mask.
We optimize the policy using PPO~\cite{schulman2017ppo}, with a learned value function to bootstrap the remaining return.

We apply this framework to \emph{long video generation}, where the policy learns to suppress accumulated errors and hallucinated content, and \emph{multi-prompt generation}, where it learns to reduce interference from previous prompts. 
The learned policies keep the generator frozen, transfer without retraining to other generators sharing the same backbone, and can be combined by summing their logits.
They improve consistency and imaging quality over training-free cache methods in long video generation and post-switch text alignment on all five generators in multi-prompt generation.
Our contributions are summarized as follows.
\begin{itemize}
  \item We introduce task-specific, denoising-step-wise KV-cache masking policies for frozen AR video diffusion models, replacing fixed rules or full-cache compression with reward-driven selection.
  \item We formulate cache masking as a sequential drop-or-\stopact MDP with counterfactual groups to credit each cache individually while accounting for dependencies among cached frames.
  % \item We show that a single learned policy transfers across generators without retraining and composes with a task-specific policy by summing logits, and that the learned masks adapt to the motion of the prompt and to the denoising step, which fixed rules cannot capture.
  \item We show that the learned policy captures prompt-dependent masking that generalizes across generators without retraining, and that policies trained for different tasks can be composed by summing their logits.
\end{itemize}

%%%%%%%%%%%%%%%%%%%%%%%%%%%%%%%%%%%%%%%%%%%%%%%%%%%%%%%%%%%%%%%%%%%%%%%%%%%
%% 2. Related Work
%%%%%%%%%%%%%%%%%%%%%%%%%%%%%%%%%%%%%%%%%%%%%%%%%%%%%%%%%%%%%%%%%%%%%%%%%%%
\section{Related Work}
\label{sec:related}

\noindent\textbf{Autoregressive video diffusion.}
Autoregressive (AR) video diffusion models generate frames or chunks sequentially, typically using causal attention and a key--value (KV) cache to condition on past outputs.
CausVid~\cite{yin2025causvid} distills a bidirectional teacher into a few-step causal student, while Self Forcing~\cite{huang2025selfforcing} trains on the model's own rollouts to reduce the train--test gap.
Subsequent work improves causal training and distillation~\cite{zhu2026causalforcing,zheng2026causalrcm,lu2026raven} or extends generation horizons through long-rollout training~\cite{cui2025selfforcingpp,liu2025rollingforcing,yang2025longlive} and long-context supervision~\cite{chen2026contextforcing}.

\noindent\textbf{KV cache management.}
Training-free approaches manage historical context through predefined mechanisms, often adapted from language models~\cite{xiao2024streamingllm,zhang2023h2o}.
These include attention sinks~\cite{yi2025deepforcing,li2026rollingsink}, positional re-indexing and cache flushing~\cite{yesiltepe2025infinityrope}, memory tokens~\cite{kim2026memrope}, structured memory~\cite{zhao2026relaxforcing}, and novelty-gated memory banks~\cite{shi2026surpriseforcing}.
Learning-based approaches instead learn to compress or select historical information~\cite{zhang2025framepack,zhang2025tinyhistory,mao2026packforcing,chen2026pafukv,wu2026pacc}, often aiming to preserve the information available from the full history.
For multi-prompt generation, prior methods recache historical frames~\cite{yang2025longlive}, flush cached content~\cite{yesiltepe2025infinityrope}, or retrieve context relevant to the new prompt~\cite{ji2025memflow}.

\noindent\textbf{RL and credit assignment for generative models.}
Reinforcement learning (RL) has been widely used to fine-tune diffusion models with reward models~\cite{black2024ddpo,liu2025flowgrpo,xue2025dancegrpo,liu2025videoalign}.
Standard GRPO~\cite{shao2024grpo} applies the same trajectory-level advantage across denoising steps, motivating methods that branch denoising trajectories to provide finer-grained credit assignment~\cite{he2025tempflowgrpo,li2026branchgrpo,ding2025treegrpo}.
Related approaches use Monte Carlo rollouts from intermediate states~\cite{kazemnejad2025vineppo}, shared-state action comparisons~\cite{schulman2015trpo,sane2025hybridgrpo}, or counterfactual baselines~\cite{foerster2018coma}.
Building on these ideas, we formulate cache masking as a sequential drop-or-\stopact MDP and use counterfactual comparisons with the same KV cache and noise to assign credit to individual drops, while keeping the generator frozen.

% Group-relative objectives~\cite{shao2024grpo} assign one advantage to an entire trajectory, and finer credit has been obtained by branching denoising trajectories~\cite{he2025tempflowgrpo,li2026branchgrpo,ding2025treegrpo}, by Monte Carlo rollouts from intermediate states~\cite{kazemnejad2025vineppo}, or by counterfactual baselines that compare an agent's action against its alternatives while the actions of the other agents are held fixed~\cite{foerster2018coma}.
% Sampling several actions from the same state with common random numbers dates back to the vine procedure of TRPO~\cite{schulman2015trpo}, and Hybrid GRPO~\cite{sane2025hybridgrpo} combines such multi-action sampling with a learned value function.

%%%%%%%%%%%%%%%%%%%%%%%%%%%%%%%%%%%%%%%%%%%%%%%%%%%%%%%%%%%%%%%%%%%%%%%%%%%
%% 3. Preliminaries
%%%%%%%%%%%%%%%%%%%%%%%%%%%%%%%%%%%%%%%%%%%%%%%%%%%%%%%%%%%%%%%%%%%%%%%%%%%
\section{Preliminaries}
\label{sec:prelim}

\subsection{AR Video Diffusion with a KV Cache}
\label{sec:prelim_ar}

An AR video diffusion model~\cite{yin2025causvid,huang2025selfforcing} generates a video as a sequence of chunks $x^1, x^2, \dots$, each consisting of a few latent frames.
Each chunk $x^t$ is generated by a few-step denoiser $G$ at decreasing noise levels $\tau_1 > \dots > \tau_D$, conditioned on a text prompt $y$ and a KV cache $\mathcal{C}^t$ of previously generated frames.
Starting from $x^t_{\tau_1} \sim \mathcal{N}(0, I)$, the denoiser predicts a clean chunk at each step and re-noises it to the next level,
\begin{equation}
\begin{aligned}
  \hat{x}^t_d &= G(x^t_{\tau_d}, \tau_d, y, \mathcal{C}^t),
&& d=1,\ldots,D,\\
x^t_{\tau_{d+1}} &= \Psi(\hat{x}^t_d,\epsilon^t_d,\tau_{d+1}),
&& d=1,\ldots,D-1,
\end{aligned}
  \label{eq:denoise}
\end{equation}
where $\Psi$ denotes forward noising with fresh noise $\epsilon^t_d \sim \mathcal{N}(0,I)$, and the final prediction gives $x^t=\hat{x}^t_D$.
For example, Self Forcing~\cite{huang2025selfforcing} distills Wan2.1~\cite{wan2025} into a four-step generator ($D=4$) with three latent frames per chunk.
At each attention layer, queries $Q$ from the current chunk attend to both its own keys and values and those stored in the cache,
\begin{equation}
  \mathrm{Attn}\big(Q,\, [K_{\mathcal{C}}; K],\, [V_{\mathcal{C}}; V]\big),
  \label{eq:attn}
\end{equation}
where $[\cdot\,;\cdot]$ denotes concatenation along the token axis.
After generation, the chunk is processed again at zero noise to update the cache, $\mathcal{C}^{t+1}=\mathrm{Update}(\mathcal{C}^t,x^t)$.
Thus, $\mathcal{C}^t$ remains fixed throughout denoising, with every cached entry available at all noise levels.

\noindent\textbf{Bounded cache.}
We adopt the bounded cache of MemRoPE~\cite{kim2026memrope}, which maintains $N=9$ cache frames comprising three sink frames, two memory frames with slow and fast exponential moving averages, and four recent frames.
Cached keys exclude rotary position embeddings, which are applied at attention time using cache-relative positions to keep positional indices within the training range.
We denote the cache by $\mathcal{C}^t=\{(K_i,V_i)\}_{i=1}^{N}$ and use it across all generators in our experiments.

\subsection{Policy Optimization}
\label{sec:prelim_rl}
We consider an episodic Markov decision process (MDP) where a policy $\pi_\theta$ selects an action $a_k \sim \pi_\theta(\cdot\mid s_k)$ at state $s_k$ and receives reward $r_k$, with episode return $\mathcal{R}=\sum_k r_k$.
Policy gradient methods optimize the policy using an advantage $A_k$, which measures the value of an action relative to the policy's expected return at $s_k$.
PPO~\cite{schulman2017ppo} maximizes the clipped surrogate objective
\begin{equation}
\mathcal{L}_{\mathrm{PPO}}(\theta)
=\mathbb{E}_k\left[
\min\left(\rho_k\hat{A}_k,
\bar{\rho}_k\hat{A}_k\right)
\right],
\label{eq:ppo}
\end{equation}
where $\rho_k=\pi_\theta(a_k\mid s_k)/\pi_{\theta_{\mathrm{old}}}(a_k\mid s_k)$ and $\bar{\rho}_k=\mathrm{clip}(\rho_k,1-\varepsilon,1+\varepsilon)$.
Clipping limits the incentive for large policy updates, allowing multiple optimization steps on collected samples.
The effectiveness of policy optimization depends on the advantage estimate $\hat{A}_k$.
Actor--critic methods learn a value function $V_\phi(s)$ and estimate $\hat{A}_k=\hat{\mathcal{R}}_k-V_\phi(s_k)$, where $\hat{\mathcal{R}}_k$ is a bootstrapped return estimate, such as a $\lambda$-return~\cite{sutton2018rl,schulman2016gae}.
In contrast, GRPO~\cite{shao2024grpo} avoids a learned critic by normalizing returns across $M$ episodes sampled for the same input,
\begin{equation}
\hat{A}^{(g)}
=\frac{\mathcal{R}^{(g)}-\operatorname{mean}_{g'}\mathcal{R}^{(g')}}
{\operatorname{std}_{g'}\mathcal{R}^{(g')}},
\label{eq:grpo}
\end{equation}
and uses $\hat{A}^{(g)}$ as the advantage of every action in episode $g$ in \cref{eq:ppo}, together with a KL penalty that keeps $\pi_\theta$ close to a reference policy.
This approach has been widely adopted for diffusion model fine-tuning~\cite{liu2025flowgrpo,xue2025dancegrpo}.
% However, when an episode constructs a cache mask through multiple drops, a shared advantage does not distinguish their individual contributions.

%%%%%%%%%%%%%%%%%%%%%%%%%%%%%%%%%%%%%%%%%%%%%%%%%%%%%%%%%%%%%%%%%%%%%%%%%%%
%% 4. Method
%%%%%%%%%%%%%%%%%%%%%%%%%%%%%%%%%%%%%%%%%%%%%%%%%%%%%%%%%%%%%%%%%%%%%%%%%%%

% ---------------------------------------------------------------------------
\section{Main Contribution:  Policy Forcing}
\label{sec:method}
 \cref{fig:method} provides an overview of Policy Forcing, which formulates cache masking as an MDP that sequentially drops individual cache entries or terminates with \stopact. Before generating each chunk $t$, the policy $\pi_\theta$ constructs the mask $m^t$ by selecting one action at a time. During training, counterfactual actions are sampled at each state $s_k$ and evaluated by a reward model. The resulting rewards and next-state values $V_\phi$ are used to compute advantages (\cref{eq:advantage}), which guide PPO updates of $\pi_\theta$ and TD learning of $V_\phi$. We detail the formulation below.

\subsection{Credit Assignment in Cache Masking}
\label{sec:credit}
Before chunk $t$ is generated, the policy selects a mask $m \in \{0,1\}^{D \times N}$, where $m_{d,i} = 1$ hides cache frame $i$ at denoising step $d$.
If the whole mask is sampled at once from a factorized policy, as in GRPO or PPO with the mask as a single action, the surrogate gradient in \cref{eq:ppo} at $\theta = \theta_{\mathrm{old}}$, where $\rho=1$ without clipping, is
\begin{equation}
  \nabla_\theta \mathcal{L}_{\mathrm{PPO}}=\hat{A}(m) \sum_{(d,i)} \nabla_\theta \log \pi_\theta(m_{d,i} \mid s),
  \label{eq:pg_oneshot}
\end{equation}
where $s$ denotes the inputs of chunk $t$.
Every drop thus receives the same advantage regardless of its own effect, and is chosen independently of the others although their effects are interdependent.

We instead build the mask one drop at a time (\cref{sec:mdp}) and estimate the advantage of each drop from counterfactual groups (\cref{sec:training}).
With these advantages and without the entropy term ($\beta = 0$), our policy loss in \cref{eq:policy_loss} has the gradient at $\theta = \theta_{\mathrm{old}}$
\begin{equation}
  -\nabla_\theta \mathcal{L}_{\pi} \propto \sum_{k} \sum_{g} \hat{A}_k^{(g)}\, \nabla_\theta \log \pi_\theta\big(a_k^{(g)} \mid s_k\big),
  \label{eq:pg_ours}
\end{equation}
where each drop receives its own advantage and is conditioned on the drops already made in $s_k$.

\subsection{Sequential Masking MDP}
\label{sec:mdp}
\noindent\textbf{MDP.}
The score of a mask is defined as $R(m) = R(x(m))$, where $x(m)$ denotes the frames generated by $G$ with mask $m$ from the KV cache $\mathcal{C}^t$ and noise $\epsilon$, and $R$ is a reward model (\cref{sec:exp_setup,sec:supp_reward}).
The state at step $k$ of the episode, the action space, and the deterministic transition are defined as follows:
\begin{gather}
  s_k = (\mathcal{C}^t, h_t, y, \mu_t, m_k), \quad m_0 = \mathbf{0}, \\
  \mathcal{A}(s_k) = \{(d,i) \mid [m_k]_{d,i} = 0\} \cup \{\stopact\}, \\
  [m_{k+1}]_{d,i} = [m_k]_{d,i} + \mathbb{I}\big[a_k = (d,i)\big],
\end{gather}
where $h_t$ are hidden features of the generator, from which prior methods also predict which cache entries to retain~\cite{chen2026pafukv,huang2024locret}, $\mu_t$ encodes the temporal position of chunk $t$ (\cref{sec:arch}), and the transition holds for every entry $(d,i)$ with the indicator function $\mathbb{I}[\cdot]$.
The initial mask $m_0 = \mathbf{0}$ denotes the full cache.
A drop $a_k = (d,i)$ drops one cache frame $i$ at denoising step $d$, whereas \stopact leaves the mask unchanged and ends the episode with the final mask $m_T$.
The deterministic transition is denoted as $m_{k+1} = m_k \oplus a_k$.
The reward of each action is defined as the gain of the transition,
\begin{equation}
  r_k = R(m_{k+1}) - R(m_k),
  \label{eq:reward}
\end{equation}
so that $r_k = 0$ for \stopact.
Since the drops already in $m_k$ are held fixed, reward $r_k$ measures the effect of $a_k$ alone.

\noindent\textbf{Optimality of the MDP.}
The sequential construction does not change the optimal mask.
The return from step $k$ is $\mathcal{R}_k = \sum_{j=k}^{T-1} \gamma^{j-k} r_j$ with a discount factor $\gamma$.
We use $\gamma = 1$, for which the rewards telescope, $\mathcal{R}_k = R(m_T) - R(m_k)$.
Since the score depends on the noise $\epsilon$, which the policy does not observe, masks are compared by their expected score $\bar{R}(m) = \mathbb{E}_{\epsilon}[R(m)]$.
The expected return of an episode thus depends only on its final mask, and every mask is reachable by dropping its entries in any order and then taking \stopact.
Hence, the objective $J(\pi) = \mathbb{E}_{\pi}[\mathcal{R}_0]$ of the MDP attains the optimum of the one-shot problem,
\begin{equation}
  \max_{\pi} J(\pi) = \max_{m} \bar{R}(m) - \bar{R}(\mathbf{0}),
  \label{eq:optimal}
\end{equation}
and the optimal policies of the MDP correspond to the optimal masks of the one-shot problem (\cref{sec:supp_optimality}).
The decomposition therefore changes how credit is assigned, but not the optimal mask.

\subsection{Policy Learning}
\label{sec:training}

 \cref{fig:method}(b) illustrates the policy learning pipeline.  
 During training, the policy samples multiple counterfactual actions at each state $s_k$. For each action, the reward model evaluates the resulting cache drop, and the next-state value $V_\phi$ is used to compute its advantage (\cref{eq:advantage}). These advantages guide the PPO update of $\pi_\theta$, while $V_\phi$ is trained through TD learning.  More details follow.

\noindent\textbf{Counterfactual groups.}
At each state $s_k$ within a sequential MDP episode, we sample a group of $M$ actions $a_k^{(g)} \sim \pi_{\theta_{\mathrm{old}}}(\cdot \mid s_k)$, $g = 1, \dots, M$, mixed with uniform exploration (\cref{sec:supp_train}).
For each sampled drop, the frames of the current chunk are regenerated with the candidate mask $m_k^{(g)} = m_k \oplus a_k^{(g)}$ and the same noise $\epsilon$, giving
\begin{equation}
  r_k^{(g)} = R\big(m_k^{(g)}\big) - R(m_k),
  \label{eq:group_reward}
\end{equation}
where $r_k^{(g)} = 0$ for \stopact, which requires no rollout.
Each candidate mask $m_k^{(g)}$ thus differs from $m_k$ by a single drop under identical noise.
The episode proceeds with one of the sampled actions chosen uniformly at random,
\begin{equation}
  m_{k+1} = m_k^{(u)}, \quad u \sim \mathcal{U}\{1, \dots, M\}.
  \label{eq:next_mask}
\end{equation}
Since the $a_k^{(g)}$ are drawn independently, $a_k = a_k^{(u)} \sim \pi_{\theta_{\mathrm{old}}}(\cdot \mid s_k)$, the episode follows the sampling policy.
The visited states and their groups form the batch $\mathcal{B}$ of an update in \cref{alg:train}.

\noindent\textbf{Advantage.}
Since the episode continues after a drop, we evaluate each sampled action by its Q-value, which bootstraps the return of the remaining episode with a learned value function $V_\phi$ of the partial mask,
\begin{equation}
  Q_k^{(g)} = r_k^{(g)} + \bar{V}\big(s_{k+1}^{(g)}\big), \quad
  Q_k^{\stopact} = \bar{V}\big(s_k^{\stopact}\big),
  \label{eq:q}
\end{equation}
where $s_{k+1}^{(g)}$ is the state with mask $m_k^{(g)}$, $s_k^{\stopact}$ is the terminal state reached by \stopact, and $\bar{V}$ is an exponential moving average (EMA) of $V_\phi$.
The group gives a counterfactual baseline, the expected Q-value under the policy~\cite{foerster2018coma}, in which the \stopact branch is weighted by its probability,
\begin{equation}
  b_k = p_k^{\stopact}\, Q_k^{\stopact} + \big(1 - p_k^{\stopact}\big)\, \frac{1}{|\mathcal{D}_k|} \sum_{g \in \mathcal{D}_k} Q_k^{(g)},
  \label{eq:baseline}
\end{equation}
where $p_k^{\stopact} = \pi_{\theta_{\mathrm{old}}}(\stopact \mid s_k)$ and $\mathcal{D}_k$ indexes the sampled drops.
Each sampled action receives the advantage
\begin{equation}
  A_k^{(g)} = Q_k^{(g)} - b_k, \quad
  A_k^{\stopact} = Q_k^{\stopact} - b_k,
  \label{eq:advantage}
\end{equation}
which we normalize over $\mathcal{B}$ to $\hat{A}_k^{(g)}$.

\noindent\textbf{Value function.}
The value function is learned by temporal-difference (TD) learning~\cite{sutton2018rl}, which regresses $V_\phi(s_k)$ at each visited state onto targets bootstrapped from $\bar{V}$.
The group provides the one-step TD target $b_k$ of \cref{eq:baseline}, which estimates $\mathbb{E}_\pi \big[Q_k^{(g)}\big]$ under the policy.

The executed path further provides the $\lambda$-return, which carries the rewards actually received later in the episode and interpolates between the one-step TD target at $\lambda = 0$ and the Monte Carlo return at $\lambda = 1$,
\begin{equation}
  \mathcal{R}_k^{\lambda} = r_k + (1 - \lambda)\, \bar{V}(s_{k+1}) + \lambda\, \mathcal{R}_{k+1}^{\lambda},
  \label{eq:lambda_return}
\end{equation}
where $r_k$ is the reward of the executed action $a_k$, $\mathcal{R}_{k+1}^{\lambda} = 0$ if $a_k$ is \stopact, and $\mathcal{R}_k^{\Lambda}$ averages $\mathcal{R}_k^{\lambda}$ over a set of values $\lambda \in \Lambda$.
The value loss is
\begin{equation}
  \begin{aligned}
    \mathcal{L}_V(\phi) = \mathbb{E}_{s_k \sim \mathcal{B}}\Big[ &\big(V_\phi(s_k) - b_k\big)^2 + \tfrac{1}{2}\big(V_\phi(s_k) - \mathcal{R}_k^{\Lambda}\big)^2 \\
    &+ V_\phi\big(s_k^{\stopact}\big)^2 \Big],
  \end{aligned}
  \label{eq:value_loss}
\end{equation}
where the last term anchors the terminal value at zero, since no reward follows \stopact.

\noindent\textbf{Action policy.}
The policy minimizes the clipped surrogate of PPO over all sampled actions, with an entropy regularization,
\begin{equation}
  \begin{aligned}
    \mathcal{L}_\pi(\theta) = -\mathbb{E}_{(s_k, a_k^{(g)}) \sim \mathcal{B}}\Big[ &\min\big(\rho_k^{(g)} \hat{A}_k^{(g)},\ \bar{\rho}_k^{(g)} \hat{A}_k^{(g)}\big) \\
    &+ \beta\, \mathcal{H}\big(\pi_\theta(\cdot \mid s_k)\big) \Big],
  \end{aligned}
  \label{eq:policy_loss}
\end{equation}
where $\rho_k^{(g)} = \pi_\theta(a_k^{(g)} \mid s_k) / \pi_{\theta_{\mathrm{old}}}(a_k^{(g)} \mid s_k)$, $\bar{\rho}_k^{(g)}$ is its clipped value as in \cref{eq:ppo}, and $\mathcal{H}$ is the entropy of the policy.
For $\hat{A}_k^{(g)} < 0$, the surrogate is further bounded below by $c\, \hat{A}_k^{(g)}$ with the dual clip~\cite{ye2020mastering}.

\noindent\textbf{Training procedure.}
As summarized in \cref{alg:train}, each update collects masking episodes at several chunks of streaming rollouts and then optimizes the value function $V_\phi$ and the policy $\pi_\theta$ with $\mathcal{L}_V$ and $\mathcal{L}_\pi$, respectively.
The architectures of $\pi_\theta$ and $V_\phi$ are detailed in \cref{sec:arch}.

% ---------------------------------------------------------------------------
% Qualitative figure: teaser_contact_sheets/drafts/figure_qualitative_v4.pptx (user-edited v1, red boxes removed, (b) headers aligned with (a), (b) prompts quoted at 11 pt; PowerPoint PDF, frames at full resolution).
\begin{figure*}[h!]
  \centering
  \includegraphics[width=\linewidth]{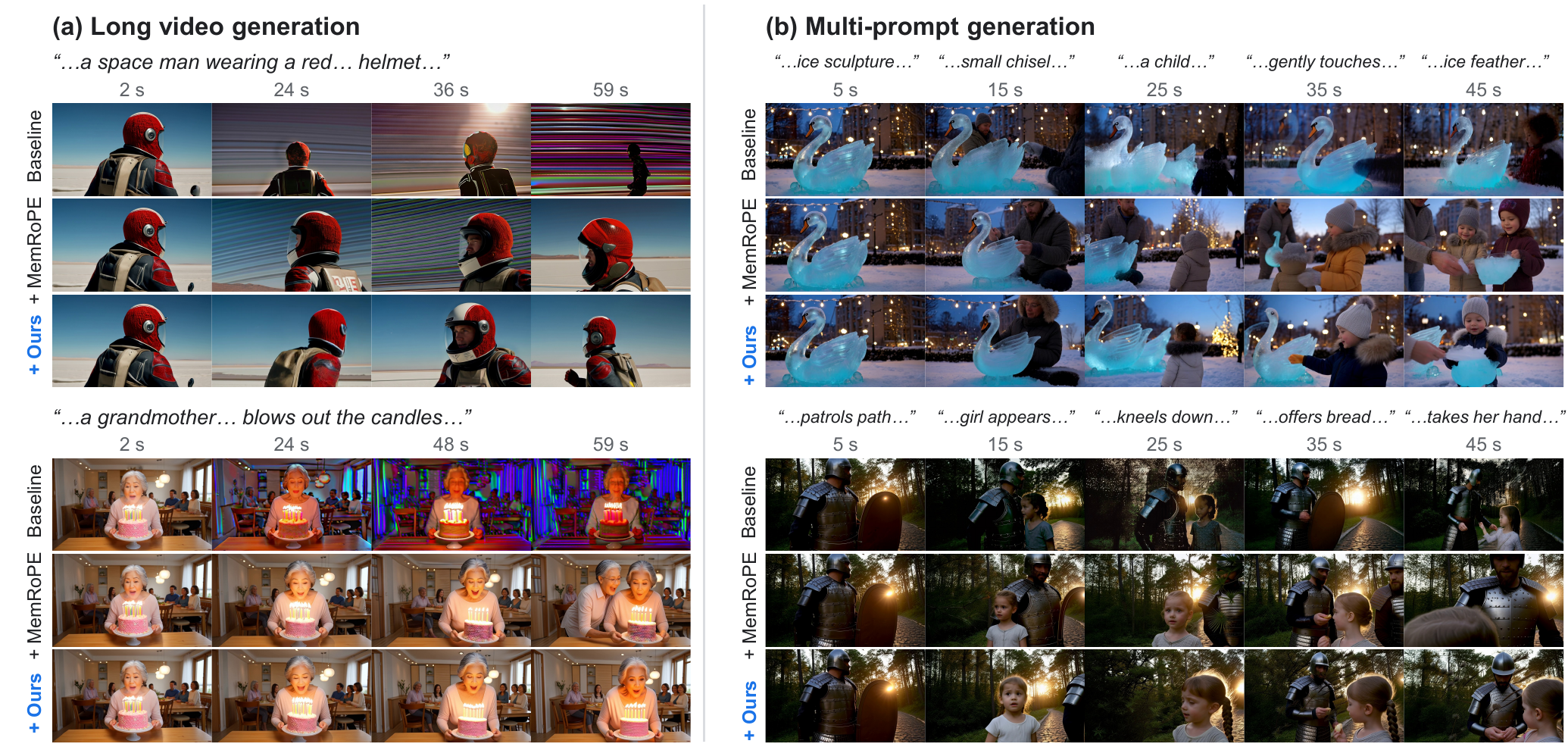}
  \caption{\textbf{Qualitative results.}
    (a) Long video generation with Self Forcing.
    (b) Multi-prompt generation with Causal Forcing (top) and Self Forcing (bottom), with one frame per prompt segment.
    Baseline is the generator without MemRoPE.}
    \vspace{-10pt}
  \label{fig:qualitative}
\end{figure*}

\begin{algorithm}[t!]
  \caption{Training the cache masking policy}
  \label{alg:train}
  \small
  \begin{algorithmic}[1]
    \Require frozen $G$, reward $R$, actor $\pi_\theta$, critic $V_\phi$, EMA critic $\bar{V}$
    \Repeat
      \State $\theta_{\mathrm{old}} \gets \theta$, \ $\mathcal{B} \gets \emptyset$
      \For{$t \in \mathcal{T}$} \Comment{chunks of streaming rollouts}
        \State $m_0 \gets \mathbf{0}$, \ $\epsilon \sim \mathcal{N}(0, I)$, \ $\bar{K} \sim \mathcal{U}\{K_{\min}, \dots, K\}$
        \For{$k = 0, 1, \dots$} \Comment{masking episode}
          \State $a_k^{(g)} \sim \pi_{\theta_{\mathrm{old}}}(\cdot \mid s_k)$, \ $g = 1, \dots, M$
          \State $r_k^{(g)} \gets R(m_k^{(g)}) - R(m_k)$ \Comment{\cref{eq:group_reward}}
          \State $A_k^{(g)} \gets Q_k^{(g)} - b_k$ \Comment{\cref{eq:q,eq:baseline,eq:advantage}}
          \State $\mathcal{B} \gets \mathcal{B} \cup \{(s_k, a_k^{(g)}, A_k^{(g)}, b_k)\}_{g=1}^{M}$
          \State $m_{k+1} \gets m_k^{(u)}$, \ $u \sim \mathcal{U}\{1, \dots, M\}$
          \If{$a_k = \stopact$ \textbf{or} $k + 1 = \bar{K}$} \textbf{break} \EndIf
        \EndFor
        \State $\mathcal{R}_k^{\Lambda} \gets \mathrm{mean}_{\lambda \in \Lambda}\, \mathcal{R}_k^{\lambda}$, \ $k = T{-}1, \dots, 0$ \Comment{\cref{eq:lambda_return}}
        \State $m^t \gets m_T$, \ $x^t \gets x(m^t)$ \Comment{\cref{eq:masked_cache}}
        \State $\mathcal{C}^{t+1} \gets \mathrm{Update}(\mathcal{C}^t, x^t)$
      \EndFor
      \State $\hat{A} \gets (A - \mathrm{mean}_{\mathcal{B}} A) / \mathrm{std}_{\mathcal{B}} A$
      \For{each epoch and minibatch of $\mathcal{B}$}
        \State $\theta \gets \theta - \alpha_\theta \nabla_\theta \mathcal{L}_\pi$, \ $\phi \gets \phi - \alpha_\phi \nabla_\phi \mathcal{L}_V$
        \State $\bar{V} \gets \eta\, \bar{V} + (1 - \eta)\, V_\phi$
      \EndFor
    \Until{converged}
  \end{algorithmic}
\end{algorithm}
% ---------------------------------------------------------------------------
\subsection{Inference}
\label{sec:inference}
At inference, only the actor is used, without the value or any reward model.
Before each chunk $t$, the actor runs a masking episode greedily from $s_0 = (\mathcal{C}^t, h_t, y, \mu_t, \mathbf{0})$,
\begin{equation}
  a_k = \argmax_{a \in \mathcal{A}(s_k)} \pi_\theta(a \mid s_k), \qquad m_{k+1} = m_k \oplus a_k,
  \label{eq:greedy}
\end{equation}
until it selects \stopact.
The final mask $m^t = m_T$ then hides cache frames at each denoising step of chunk $t$, replacing $\mathcal{C}^t$ in \cref{eq:denoise} with
\begin{equation}
  \mathcal{C}^t_d = \big\{(K_i, V_i) \in \mathcal{C}^t \mid [m^t]_{d,i} = 0\big\}, \quad d = 1, \dots, D,
  \label{eq:masked_cache}
\end{equation}
whereas the cache update $\mathcal{C}^{t+1} = \mathrm{Update}(\mathcal{C}^t, x^t)$ of \cref{sec:prelim_ar} attends to the full $\mathcal{C}^t$.
The episode of chunk $t{+}1$ then starts again from $m_0 = \mathbf{0}$ on the updated cache $\mathcal{C}^{t+1}$ and features $h_{t+1}$.
Since the cache and the hidden features are already computed by the generator, each decision costs one forward pass of the lightweight actor per action.
Policies trained for different tasks can be composed by summing their logits, $z_a = z_a^{(1)} + z_a^{(2)}$, before \cref{eq:greedy}.

%%%%%%%%%%%%%%%%%%%%%%%%%%%%%%%%%%%%%%%%%%%%%%%%%%%%%%%%%%%%%%%%%%%%%%%%%%%
%% 5. Experiments
%%%%%%%%%%%%%%%%%%%%%%%%%%%%%%%%%%%%%%%%%%%%%%%%%%%%%%%%%%%%%%%%%%%%%%%%%%%

\section{Experiments}
\label{sec:exp}

\label{sec:exp_setup}
\noindent\textbf{Training data.}
We train all policies on Self Forcing~\cite{huang2025selfforcing}, built on Wan2.1-T2V-1.3B~\cite{wan2025}, with the MemRoPE cache (\cref{sec:prelim_ar}) and the generator kept frozen.
The long-video policy is trained on 4,096 prompts from VidProM~\cite{wang2024vidprom}, and the multi-prompt policy is trained on two-prompt sequences from SVI~\cite{li2025svi}.
\Cref{sec:supp_impl} gives the remaining details and all hyperparameters.

\noindent\textbf{Reward.}
The reward combines the visual quality, motion quality, and text alignment heads of VideoAlign~\cite{liu2025videoalign} with a temporal-quality term that penalizes flicker at chunk boundaries (\cref{sec:supp_reward}).

\noindent\textbf{Benchmarks.}
For long video generation, we use the 128 refined MovieGenBench prompts~\cite{polyak2024moviegen} adopted by MemRoPE~\cite{kim2026memrope}.
For multi-prompt generation, we use the 100 six-prompt sequences released with MemFlow~\cite{ji2025memflow}, in which the prompt changes about every 10\,s, and every method recaches the most recent frames under the new prompt at each switch~\cite{yang2025longlive}.
All videos last 60\,s, and all methods share the initial noise of each prompt.
At inference, the actor drops cache frames until it selects \stopact.

\noindent\textbf{Metrics.}
We report six quality dimensions of VBench-Long~\cite{huang2024vbench,huang2024vbenchpp}, which cover consistency, motion, and quality.
For multi-prompt generation, we additionally measure the text alignment between each prompt and its segment with ViCLIP~\cite{wang2024internvid}, averaged over the five segments that follow a switch.
We also count flicker and spike events, which measure abrupt changes within a chunk, per video with the detector of our temporal reward (\cref{sec:supp_reward}).

% ---------------------------------------------------------------------------
\begin{table}[t]
  \centering
  \caption{\textbf{Long video generation} on 128 MovieGenBench prompts (60\,s).
    All methods run on the Self Forcing model.
    Subj./Bkg.: subject/background consistency, Mot.: motion smoothness, Dyn.: dynamic degree, Aes./Img.: aesthetic/imaging quality, Flick./Spike: flicker and spike events per video (lower is better).
    \textbf{Bold}: best, \underline{underline}: second best.}
  \label{tab:long}
  \footnotesize
  \setlength{\tabcolsep}{2pt}
  \begin{adjustbox}{max width=\linewidth}
  \begin{tabular}{@{}l cccccc cc@{}}
    \toprule
    Method & Subj. & Bkg. & Mot. & Dyn. & Aes. & Img. & Flick.$\downarrow$ & Spike$\downarrow$ \\
    \midrule
    Self Forcing          & 96.51 & \underline{96.09} & \underline{98.21} & 38.62 & 55.40 & 66.23 & 1.93 & 3.93 \\
    \midrule
    % NOTE: "self_forcing" arm of memrope_bench60_v45s800_900_1000_v46s800_20261022 (corrected_long/historical),
    % config memrope_bench60_v38s800_v39s1000_20261008/configs/self_forcing.yaml: sink 3, window 12, eviction,
    % use_block_rope: false (wan/modules/causal_model.py: "Growing RoPE") -- verify before submission.
    Infinity-RoPE         & 96.28 & 95.76 & 98.07 & 58.15 & 57.96 & 66.95 & 5.16 & 7.16 \\
    Deep Forcing             & 96.37 & 95.92 & 98.01 & \underline{67.76} & \underline{58.18} & 67.99 & 3.61 & 3.09 \\
    Relax Forcing         & 96.41 & 95.77 & 97.67 & \textbf{72.19} & \textbf{58.48} & \underline{68.60} & 5.05 & 1.27 \\
    MemRoPE                     & \underline{96.76} & 96.06 & 98.11 & 56.54 & 57.24 & 68.54 & \textbf{0.15} & \textbf{0.91} \\
    \rowcolor{oursrow}
    \quad + Ours                                      & \textbf{96.86} & \textbf{96.10} & \textbf{98.25} & 59.27 & 57.57 & \textbf{69.28} & \underline{0.56} & \underline{1.08} \\
    % \midrule
    % \multicolumn{9}{@{}l}{\textit{Trained on long videos}} \\
    % LongLive~\cite{yang2025longlive}                 & 97.57 & 96.56 & 98.69 & 45.78 & 59.88 & 68.67 & -- & -- \\
    % Rolling Forcing~\cite{liu2025rollingforcing}     & 97.80 & 96.61 & 98.62 & 33.88 & 59.49 & 70.31 & -- & -- \\
    \bottomrule
  \end{tabular}
  \end{adjustbox}
  % \vspace{-10pt}
\end{table}
% ---------------------------------------------------------------------------

% ---------------------------------------------------------------------------
\begin{table}[t]
  \centering
  \caption{\textbf{Transfer to other generators} on long video generation, without retraining.
    ``+\,MemRoPE'' replaces the original sliding-window cache, and ``+\,Ours'' adds our policy to it.
    RAVEN$^\ast$: RAVEN after CM-GRPO fine-tuning~\cite{lu2026raven}.}
  \label{tab:transfer}
  \footnotesize
  \setlength{\tabcolsep}{2pt}
  \begin{adjustbox}{max width=\linewidth}
  \begin{tabular}{@{}l cccccc cc@{}}
    \toprule
    Method & Subj. & Bkg. & Mot. & Dyn. & Aes. & Img. & Flick.$\downarrow$ & Spike$\downarrow$ \\
    \midrule
    CausVid                & 95.61 & 96.02 & 96.73 & 45.26 & 50.14 & 57.78 & 4.18 & \textbf{4.51} \\
    \quad + MemRoPE        & \underline{96.79} & \underline{96.36} & \underline{97.29} & \textbf{63.57} & \underline{54.72} & \underline{64.02} & \textbf{1.82} & \underline{5.26} \\
    \rowcolor{oursrow}
    \quad + Ours           & \textbf{97.04} & \textbf{96.40} & \textbf{97.40} & \textbf{63.57} & \textbf{56.10} & \textbf{65.67} & \underline{2.30} & 5.88 \\
    \midrule
    Causal Forcing         & \underline{95.23} & \textbf{95.22} & \underline{96.59} & 81.41 & \textbf{57.80} & 67.97 & 4.09 & 4.91 \\
    \quad + MemRoPE        & 95.08 & 95.03 & 96.56 & \textbf{91.02} & 56.48 & \underline{68.76} & \textbf{0.26} & \textbf{1.89} \\
    \rowcolor{oursrow}
    \quad + Ours           & \textbf{95.44} & \underline{95.18} & \textbf{96.79} & \underline{89.43} & \underline{57.75} & \textbf{69.40} & \underline{3.03} & \underline{2.45} \\
    \midrule
    RAVEN                  & 95.93 & 95.44 & 98.37 & 71.22 & \underline{57.16} & 63.39 & 6.10 & 9.41 \\
    \quad + MemRoPE        & \underline{96.25} & \underline{95.59} & \underline{98.38} & \underline{85.57} & 56.99 & \underline{65.11} & \textbf{0.35} & \underline{2.93} \\
    \rowcolor{oursrow}
    \quad + Ours           & \textbf{96.31} & \textbf{95.61} & \textbf{98.43} & \textbf{85.60} & \textbf{57.54} & \textbf{65.13} & \underline{1.80} & \textbf{2.73} \\
    \midrule
    RAVEN$^\ast$           & 95.54 & 95.18 & \underline{98.21} & 75.96 & \textbf{56.86} & 63.87 & 8.81 & 9.34 \\
    \quad + MemRoPE        & \underline{95.75} & \underline{95.24} & 98.12 & \textbf{90.99} & 55.59 & \underline{65.58} & \textbf{0.23} & \textbf{2.73} \\
    \rowcolor{oursrow}
    \quad + Ours           & \textbf{95.95} & \textbf{95.33} & \textbf{98.22} & \underline{88.20} & \underline{56.61} & \textbf{65.95} & \underline{2.14} & \underline{3.48} \\
    \bottomrule
  \end{tabular}
  \end{adjustbox}
  % \vspace{-10pt}
\end{table}
% ---------------------------------------------------------------------------

\subsection{Long Video Generation}
\label{sec:exp_long}

We compare with methods that extend a generator trained on short clips to long videos without changing its weights: Self Forcing with its rolling cache~\cite{huang2025selfforcing}, Infinity-RoPE~\cite{yesiltepe2025infinityrope}, MemRoPE~\cite{kim2026memrope}, Deep Forcing~\cite{yi2025deepforcing}, and Relax Forcing~\cite{zhao2026relaxforcing}.
% For reference, we also report LongLive~\cite{yang2025longlive} and Rolling Forcing~\cite{liu2025rollingforcing}, which fine-tune the generator on long videos.

Our policy is the only method that adds motion over MemRoPE without giving up consistency (\cref{tab:long,fig:qualitative}).
It achieves the best subject and background consistency, motion smoothness, and imaging quality, and since it only hides parts of the MemRoPE cache, this gain comes from masking alone.
The other methods trade consistency for motion. Infinity-RoPE, Deep Forcing, and Relax Forcing produce more motion than MemRoPE but are less consistent, and they flicker several times per video, whereas ours flickers less than once.
% The methods that fine-tune the generator on long videos remain more consistent, yet our policy, which leaves the generator untouched, matches or exceeds their Q6 by producing more motion.

\subsection{Transfer to Other Generators}
\label{sec:exp_transfer}

We apply the long-video policy, trained on Self Forcing, to four generators: CausVid~\cite{yin2025causvid}, Causal Forcing~\cite{zhu2026causalforcing}, and RAVEN~\cite{lu2026raven} before and after its consistency-model GRPO fine-tuning (CM-GRPO).

In \cref{tab:transfer}, the policy transfers without retraining on all four generators, although they differ from Self Forcing in their training objective and sampling schedule.
On every generator, it attains the best subject consistency, motion smoothness, and imaging quality, raises aesthetic quality over the MemRoPE cache, and flickers less than the original cache.

% ---------------------------------------------------------------------------
\begin{table}[t]
  \centering
  \caption{\textbf{Multi-prompt generation} on 100 six-prompt sequences of MemFlow~\cite{ji2025memflow}.
    ViCLIP: text alignment over the five segments after a switch. The multi-prompt policy is composed with long-video generation policy after each switch.}
  \label{tab:multi}
  \footnotesize
  \setlength{\tabcolsep}{2pt}
  \begin{adjustbox}{max width=\linewidth}
  \begin{tabular}{@{}l c cccccc cc@{}}
    \toprule
    Method & ViCLIP & Subj. & Bkg. & Mot. & Dyn. & Aes. & Img. & Flick.$\downarrow$ & Spike$\downarrow$ \\
    \midrule
    Self Forcing           & \underline{23.96} & 97.09 & 96.07 & 98.70 & \textbf{44.93} & \underline{60.51} & 71.78 & 5.54 & 8.77 \\
    \quad + MemRoPE        & 23.68 & \underline{97.41} & \underline{96.31} & \underline{98.94} & 43.40 & 60.02 & \underline{73.60} & \textbf{0.04} & \textbf{0.55} \\
    \rowcolor{oursrow}
    \quad + Ours           & \textbf{24.19} & \textbf{97.46} & \textbf{96.32} & \textbf{98.95} & \underline{44.00} & \textbf{60.52} & \textbf{73.82} & \underline{0.34} & \underline{0.64} \\
    \midrule
    CausVid                & 18.00 & 96.63 & 96.30 & 98.19 & 26.97 & 53.13 & 63.31 & 3.91 & 3.78 \\
    \quad + MemRoPE        & \underline{20.81} & \textbf{97.53} & \textbf{96.61} & \textbf{98.33} & \underline{43.67} & \underline{58.39} & \underline{71.03} & \textbf{0.88} & \textbf{2.43} \\
    \rowcolor{oursrow}
    \quad + Ours           & \textbf{22.00} & \underline{97.41} & \underline{96.50} & \textbf{98.33} & \textbf{47.03} & \textbf{59.05} & \textbf{71.58} & \underline{1.12} & \underline{2.92} \\
    \midrule
    Causal Forcing         & \underline{24.69} & 95.08 & 94.79 & \underline{97.71} & 66.27 & \underline{59.03} & 70.60 & 5.02 & 7.78 \\
    \quad + MemRoPE        & 24.17 & \underline{95.17} & \underline{94.91} & 97.61 & \textbf{81.43} & 58.84 & \underline{72.57} & \textbf{0.21} & \textbf{1.19} \\
    \rowcolor{oursrow}
    \quad + Ours           & \textbf{25.91} & \textbf{95.45} & \textbf{95.05} & \textbf{97.90} & \underline{80.80} & \textbf{60.49} & \textbf{73.63} & \underline{4.54} & \underline{3.11} \\
    \midrule
    RAVEN                  & 25.27 & 94.99 & 94.82 & \underline{98.68} & 62.30 & 57.67 & 63.29 & 6.87 & 12.89 \\
    \quad + MemRoPE        & \underline{25.38} & \underline{95.26} & \underline{94.95} & 98.65 & \textbf{86.60} & \underline{58.56} & \underline{67.25} & \textbf{0.27} & \textbf{3.00} \\
    \rowcolor{oursrow}
    \quad + Ours           & \textbf{26.20} & \textbf{95.41} & \textbf{95.02} & \textbf{98.69} & \underline{84.00} & \textbf{59.66} & \textbf{67.71} & \underline{3.05} & \underline{4.56} \\
    \midrule
    RAVEN$^\ast$           & \underline{25.26} & \underline{94.51} & 94.55 & \underline{98.47} & 61.93 & \underline{57.37} & 64.95 & 10.53 & 13.61 \\
    \quad + MemRoPE        & 24.70 & \underline{94.51} & \underline{94.56} & 98.27 & \textbf{92.03} & 56.15 & \underline{68.54} & \textbf{0.20} & \textbf{2.78} \\
    \rowcolor{oursrow}
    \quad + Ours           & \textbf{26.12} & \textbf{94.69} & \textbf{94.64} & \textbf{98.48} & \underline{89.17} & \textbf{58.27} & \textbf{68.97} & \underline{3.03} & \underline{5.48} \\
    \bottomrule
  \end{tabular}
  \end{adjustbox}
  % \vspace{-10pt}
\end{table}
% NOTE: Self Forcing and Self Forcing + MemRoPE rows: 2026-10-10 videos, subject/background rescored on 2026-11-11
% (memrope_memflow100_self_forcing_20261010).
% ---------------------------------------------------------------------------

% ---------------------------------------------------------------------------
\begin{figure}[t]
  \centering
  \includegraphics[width=\linewidth]{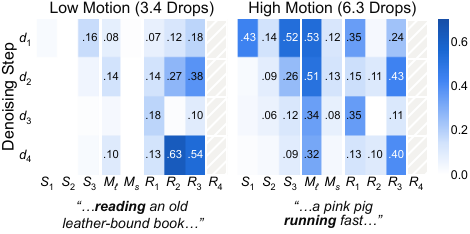}
  \caption{\textbf{Where the policy masks.}
    Drops per decision on the long-video benchmark for low- and high-motion prompts.
    $S_{1:3}$: sink, $M_\ell, M_s$: long- and short-term memory, $R_{1:4}$: recent frames.}
    % \vspace{-10pt}
  \label{fig:analysis}
\end{figure}
% ---------------------------------------------------------------------------

% ---------------------------------------------------------------------------
% Quality over time (Self Forcing, MemRoPE, Ours) and drops around a prompt switch in one figure:
% scratchpad make_analysis_combo.py, variant A (two y-axes). Replaces analysis_switch.pdf and quality_over_time.pdf.
\begin{figure}[t]
  \centering
  \includegraphics[width=\linewidth]{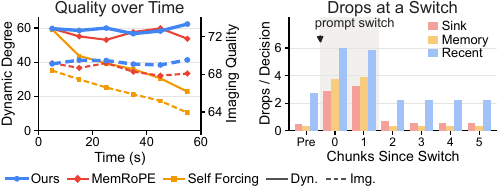}
  \caption{\textbf{Quality over time and drops at a prompt switch.}
    (Left) Dynamic degree and imaging quality on the long-video benchmark, averaged over 10-s windows.
    (Right) Drops per decision of cache frames on prompt switch.
    }
  \vspace{-10pt}
  \label{fig:quality_switch}
\end{figure}
% ---------------------------------------------------------------------------

% ---------------------------------------------------------------------------
\begin{figure*}[th]
  \centering
  \includegraphics[width=\linewidth]{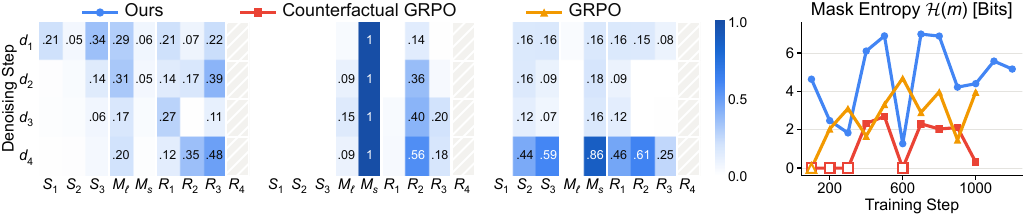}
  \caption{\textbf{Mask collapse without the sequential MDP.}
    (Left) Drop rate of each (denoising step, cache frame) pair on the long-video benchmark ablation.
    (Right) Entropy of the mask during training. Open markers indicate that the policy drops nothing.}
    \vspace{-5pt}
  \label{fig:ablation}
\end{figure*}
% ---------------------------------------------------------------------------

% ---------------------------------------------------------------------------
\begin{figure}[th]
  \centering
  \includegraphics{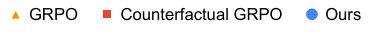}\\[2pt]
  \begin{minipage}[t]{0.49\linewidth}
    \centering
    \includegraphics[width=\linewidth]{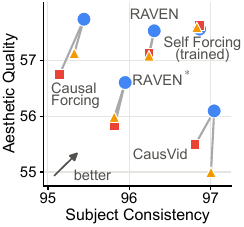}\\[-1pt]
    {\small (a) Long Video Generation}
  \end{minipage}\hfill
  \begin{minipage}[t]{0.49\linewidth}
    \centering
    \includegraphics[width=\linewidth]{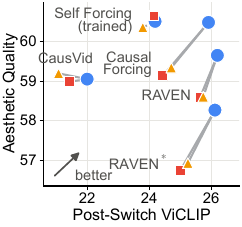}\\[-1pt]
    {\small (b) Multi-Prompt Generation}
  \end{minipage}
  \caption{\textbf{Transfer of the ablated policies.}
    Each gray line connects the ablation on one generator.
    All are trained on Self Forcing and applied to the others without retraining.}
    \vspace{-5pt}
  \label{fig:ablation_transfer}
\end{figure}
% ---------------------------------------------------------------------------
\subsection{Multi-Prompt Generation}
\label{sec:exp_multi}

We compose the long-video and multi-prompt policies by summing their logits (\cref{sec:inference}) for the two chunks after each switch, and use the long-video policy alone elsewhere.
We evaluate the composition on Self Forcing and on the four generators of \cref{sec:exp_transfer}, all without retraining.
Composing the two policies gives the best post-switch alignment on every generator (\cref{tab:multi,fig:qualitative}).
The MemRoPE cache alone even lowers it on Self Forcing, Causal Forcing, and RAVEN$^\ast$. Our policy hides the memory frames, which retain the previous prompt, after a switch (\cref{sec:supp_switch}) and raises the alignment above the original cache on all five generators.
The better alignment does not come at the expense of quality. Aesthetic and imaging quality are also the best on all five generators, and flicker and spike events are fewer than with the original cache on every generator.

\subsection{Analysis}
\label{sec:exp_analysis}

\noindent\textbf{The policy curbs error accumulation.}
Our policy keeps the amount of motion and the imaging quality constant over the minute, whereas Self Forcing gradually freezes and MemRoPE loses both from the first to the last 10\,s (\cref{fig:quality_switch}, left).

\noindent\textbf{The mask follows the motion of the prompt.}
For high-motion prompts, the policy drops sink and memory frames at the early denoising steps, which determine the coarse layout and motion~\cite{choi2022p2,balaji2022ediffi}, whereas for low-motion prompts it keeps them and drops mainly recent frames (\cref{fig:analysis}).
High-motion prompts also receive nearly twice as many drops, and across all prompts the dynamic degree correlates with the number of sink drops (Spearman $\rho = 0.66$, $p < 10^{-12}$).

\noindent\textbf{Prompt switches trigger more drops.}
Right after a switch, the composed policy drops about 3.6 times as many entries as before the first switch, and the drops return to their usual level once the composition ends (\cref{fig:quality_switch}, right).
\Cref{sec:supp_switch} shows where these drops fall.

\subsection{Ablation Study}
\label{sec:exp_ablation}

To examine how the sequential MDP and the counterfactual group each contribute to credit assignment, we ablate them with two variants that predict the whole mask in one shot: \textbf{GRPO}, which removes both, and \textbf{counterfactual GRPO}, which removes only the sequential MDP (\cref{sec:supp_ablation_setup}).

Without the sequential MDP, the policy collapses onto a nearly fixed mask (\cref{fig:ablation}), and the mask entropy falls from 8.38 bits for ours to 4.62 for GRPO and 3.98 for counterfactual GRPO.
Since both GRPO and counterfactual GRPO collapse, the counterfactual group cannot prevent the mask from collapsing to a fixed one, and the sequential MDP is crucial for assigning credit to each drop. 

The fixed mask overfits to the generator it is trained on rather than forming a general cache policy, therefore it does not transfer to other generators (\cref{fig:ablation_transfer}).
On Self Forcing, the variants match ours, whereas on every other generator ours is the best of the three in subject consistency and aesthetic quality for long videos and in post-switch alignment for multi-prompt generation.

%%%%%%%%%%%%%%%%%%%%%%%%%%%%%%%%%%%%%%%%%%%%%%%%%%%%%%%%%%%%%%%%%%%%%%%%%%%
%% 6. Conclusion
%%%%%%%%%%%%%%%%%%%%%%%%%%%%%%%%%%%%%%%%%%%%%%%%%%%%%%%%%%%%%%%%%%%%%%%%%%%
\section{Conclusion}
\label{sec:conclusion}

We presented a Policy Forcing, a learned policy that masks the KV cache of a frozen autoregressive video diffusion model separately at each denoising step.
Formulating masking as a sequential MDP with counterfactual groups lets a single video reward credit each drop.
The cache policies trained on Self Forcing for long video generation and multi-prompt generation perform robustly in a generator-agnostic manner, transferring to four other generators without retraining.
The learned masks also adapt to the prompt, dropping more long-range context for high-motion prompts.

However, our policy learns which entries to drop from the existing bounded cache (e.g., MemRoPE), so a cache with a different writing rule requires retraining the policy.
Learning how to write the cache and how to read it altogether within a single policy is therefore an important direction for future work.
Beyond this, the learned drops differ markedly across denoising steps and cache frames, which suggests that each denoising step relies on a different part of the cache.
Understanding this dependence in depth could guide the design of caches for autoregressive video diffusion.

\section*{LLM Usage Statement}
We used Claude (Anthropic) and Codex (OpenAI) to debug base code and run the training and evaluation code under the authors' direction, to write the plotting scripts that generate figures from our logged results, and to revise the authors' drafts of the text and captions.
All reported numbers and generated videos were produced by our experimental pipelines, not by AI tools.
The research ideas were developed by the authors, who reviewed all outputs and take full responsibility for the paper.

{
    \small
    \bibliographystyle{ieeenat_fullname}
    \bibliography{main}
}

%%%%%%%%%%%%%%%%%%%%%%%%%%%%%%%%%%%%%%%%%%%%%%%%%%%%%%%%%%%%%%%%%%%%%%%%%%%
%% Appendix (move to the supplementary file before submission)
%%%%%%%%%%%%%%%%%%%%%%%%%%%%%%%%%%%%%%%%%%%%%%%%%%%%%%%%%%%%%%%%%%%%%%%%%%%
\clearpage
\appendix

\section{Optimality of the Sequential Masking MDP}
\label{sec:supp_optimality}

\noindent\textbf{Equivalence to the one-shot problem.}
Within a fixed chunk, let $\gamma = 1$, $\bar{R}(m) = \mathbb{E}_{\epsilon}[R(m)]$, and $\mathcal{M}^\star = \argmax_{m} \bar{R}(m)$, and let $P_\pi$ be the distribution of the final mask $m_T$ under a policy $\pi$.
Each drop hides a visible entry, so every episode terminates, and the rewards telescope to $\mathcal{R}_0 = R(m_T) - R(\mathbf{0})$.
Since the states do not contain $\epsilon$, $m_T$ is independent of $\epsilon$, and
\begin{equation}
  J(\pi) = \mathbb{E}_{m_T \sim P_\pi}\big[\bar{R}(m_T)\big] - \bar{R}(\mathbf{0}) \le \max_{m} \bar{R}(m) - \bar{R}(\mathbf{0}),
  \label{eq:supp_objective}
\end{equation}
with equality if and only if $P_\pi(\mathcal{M}^\star) = 1$, which the policy that drops the entries of any $m^\star \in \mathcal{M}^\star$ and then takes \stopact attains.

\noindent\textbf{Truncated episodes.}
During training, an episode is truncated after $\bar{K}$ drops and bootstrapped at $s_{\bar{T}}$ with $\bar{T} = \min(T, \bar{K})$ (\cref{sec:supp_train}).
Let $V^\pi(s) = \mathbb{E}_\pi[\mathcal{R}_k \mid s_k = s]$, with $V^\pi = 0$ after \stopact.
Since $\bar{K}$ is independent of the episode and not part of the state, bootstrapping with $V^\pi$ preserves the objective~\cite{pardo2018timelimits},
\begin{equation}
  \mathbb{E}\Big[\sum_{k<\bar{T}} r_k + V^\pi(s_{\bar{T}})\Big] = J(\pi),
  \label{eq:supp_truncation}
\end{equation}
so truncation leaves the maximizers of \cref{eq:supp_objective} unchanged.
With a learned value function, \cref{eq:supp_truncation} holds up to its error, and during training the policy acts only in states with fewer than $K$ drops.
Both results hold for the restricted action space $i < N$ of our implementation, with $\max_m$ over the reachable masks.

\section{Policy and Value Function Architecture}
\label{sec:arch}

\begin{figure}[t]
  \centering
  \includegraphics[width=\linewidth]{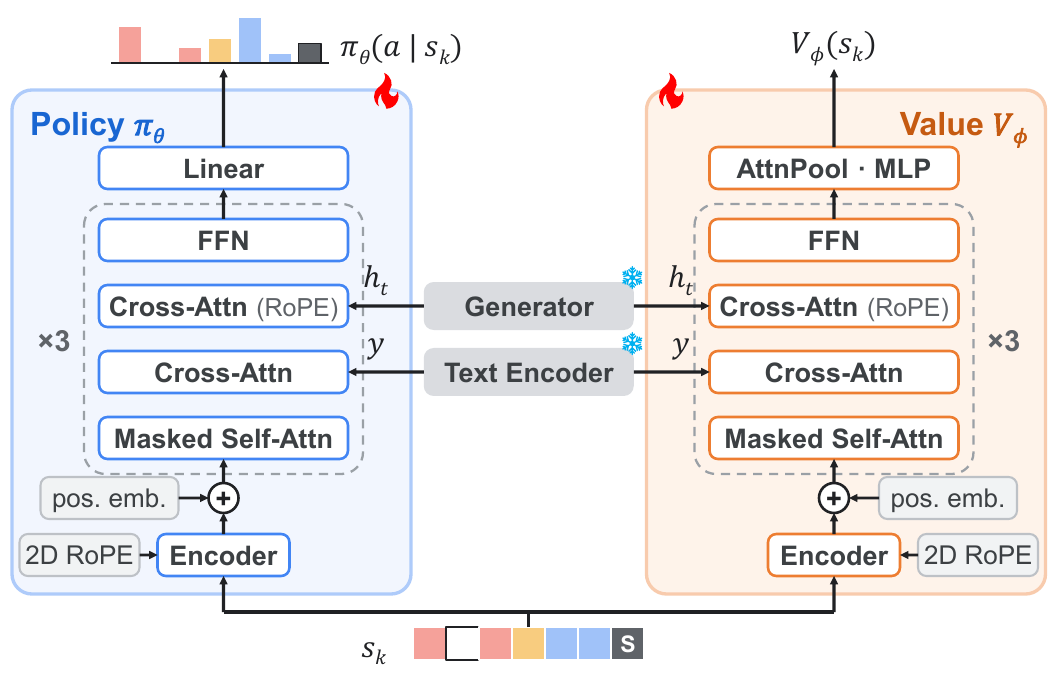}
  \caption{\textbf{Architecture of the policy and value networks}, Both take KV cache and a \stopact token (S), and the policy outputs the probability of each action, and the value function outputs the expected return of the current state.}
  \vspace{-10pt}
  \label{fig:arch}
\end{figure}

The policy $\pi_\theta$ and the value function $V_\phi$ are separate networks with the same design (\cref{fig:arch}), with a hidden size of 256 and eight attention heads.

\noindent\textbf{Input tokens.}
The state $s_k$ is given as one token for each cache entry and one \stopact token.
The encoder summarizes the keys and values of each cache frame, taken from the 16th of the generator's 30 blocks, with two self-attention layers with 2D RoPE over the spatial patches of the frame.
The position embedding adds learnable embeddings of the denoising step and the cache frame and an MLP embedding of the progress $\mu_t = 1 - \exp(-\ell_t / 48)$, where $\ell_t$ is the index of the first latent frame of chunk $t$.

\noindent\textbf{Transformer blocks.}
Three blocks follow, each with masked self-attention, in which dropped entries are hidden as keys, cross-attention to the text embeddings of the prompt $y$, cross-attention to the hidden states $h_t$ of the 15th generator block~\cite{yu2026videomirai}, with 1D temporal RoPE, and a feed-forward layer.

\noindent\textbf{Policy head.}
The policy reads the logit of each drop from the token of its entry with a linear head and the logit of \stopact from the \stopact token, and takes a softmax over the legal actions $\mathcal{A}(s_k)$.
It has 8.35M parameters and is the only network used at inference.

\noindent\textbf{Value head.}
The value function pools all tokens with attention pooling and an MLP and predicts one value per reward component, which are combined with the reward weights (\cref{sec:supp_reward}).
It has 8.42M parameters.

% Architecture figure: teaser_contact_sheets/drafts/figure_arch_v6.pptx (PowerPoint PDF, single column at the print scale of Figure 2).

\section{Implementation Details}
\label{sec:supp_impl}

\subsection{Reward}
\label{sec:supp_reward}
The reward is a weighted sum of four components of the regenerated frames $x$, $R(x) = \sum_c (w_c / \sigma_c)\, R_c(x)$, for visual quality (VQ), motion quality (MQ), text alignment (TA), and temporal quality (TQ).
Each $\sigma_c$ is the standard deviation of $R_c$ under random drops, so that the four components contribute on a common scale.
% , with $\sigma = (0.0171, 0.0480, 0.0707, 0.412)$ for the long-video policy and $\sigma_{\mathrm{TQ}} = 0.572$ for the multi-prompt policy.
For the long-video policy, $R$ scores chunks $t$ and $t{+}1$, whereas for the multi-prompt policy it scores the frames after the switch, so that TA measures the alignment with the new prompt.
VQ, MQ, and TA are the outputs of VideoAlign~\cite{liu2025videoalign} on eight frames sampled from the scored window. w is set as $w=(0.41, 0.251, 0.370, 0.290)$.

\noindent\textbf{Temporal quality.}
TQ penalizes abrupt changes between adjacent frames that the overall motion does not explain.
Let $\rho_j$ be the photometric residual of the adjacent frame pair $j$ after warping one frame onto the other with the optical flow of SEA-RAFT~\cite{wang2024searaft}.
We compare each residual with those of nearby pairs on a log scale,
\begin{equation}
  c_j = \log \rho_j - \log \operatorname*{median}_{l \in \mathcal{W}(j)} \rho_l,
  \label{eq:tq_contrast}
\end{equation}
where $\mathcal{W}(j)$ is a window of nearby pairs that excludes the chunk boundaries, so that $c_j$ cancels the motion level that pair $j$ shares with its neighbors.
TQ penalizes the excess contrast at the chunk boundaries $\mathcal{S}$ and the largest excess within each chunk $n \in \mathcal{N}$ of the scored window,
\begin{equation}
  R_{\mathrm{TQ}} = -\frac{1}{|\mathcal{S}|} \sum_{s \in \mathcal{S}} [c_s - \tau_s]_+ - \frac{1}{|\mathcal{N}|} \sum_{n \in \mathcal{N}} \Big[\max_{j \in n} c_j - \tau_n\Big]_+,
  \label{eq:tq}
\end{equation}
with tolerances $\tau_s = 0.3$ and $\tau_n = 1.0$, which tolerate residuals up to about 1.4 and 2.7 times the local median.
For evaluation, we count a boundary whose residual exceeds about 2 times the local median ($c_s > 0.76$) as a flicker event and a chunk whose largest residual exceeds about 3.5 times the local median ($\max_{j \in n} c_j > 1.25$) as a spike event.
% For the multi-prompt policy, the boundary at the prompt switch is not scored.

\subsection{Training}
\label{sec:supp_train}
Each group contains $M = 3$ actions sampled from $\pi_{\theta_{\mathrm{old}}}$ mixed with a uniform distribution over the legal actions with weight 0.1.
We never drop the most recent cache frame, \ie, drops are restricted to $i < N$.
To bound the number of rollouts, each training episode is truncated after $\bar{K} \sim \mathcal{U}\{K_{\min}, \dots, K\}$ drops, with the budget $K$ in \cref{tab:hparams}, and the value function is bootstrapped at the truncated state~\cite{pardo2018timelimits}, which leaves the objective unchanged (\cref{sec:supp_optimality}).
The $\lambda$-returns of \cref{eq:lambda_return} use $\Lambda = \{0, 0.5, 0.9, 1\}$ with equal weights.
Each update uses 21 states, for the long-video policy and 10 states for the multi-prompt policy, and training takes about two days.
\Cref{tab:hparams} lists the hyperparameters of the two policies.

\begin{table}[h]
  \centering
  \caption{\textbf{Hyperparameters.}}
  \label{tab:hparams}
  \footnotesize
  \setlength{\tabcolsep}{4pt}
  \begin{tabular}{@{}l cc@{}}
    \toprule
    & Long video & Multi-prompt \\
    \midrule
    Training prompts & VidProM (4,096) & SVI (2,070) \\
    GPUs $\times$ states per GPU & $3 \times 7$ & $2 \times 5$ \\
    % Decisions per update & 4 & 8 \\
    Group size $M$ & 3 & 3 \\
    % Budget $K$ & 5 & 6 \\
    Truncation depth $\bar{K}$ & $\mathcal{U}\{2, \dots, 5\}$ & $\mathcal{U}\{4, \dots, 6\}$ \\
    Uniform mixing weight & 0.1 & 0.1 \\
    \stopact mixing weight & 0.1 & 0 \\
    PPO clip / dual clip & 0.4 / 1.4 & 0.4 / 1.4 \\
    Epochs / minibatch & 4 / 21 & 4 / 32 \\
    Target KL & 0.15 & 0.15 \\
    Entropy coefficient $\beta$ & 0.03 & 0.03 \\
    $\Lambda$ (equal weights) & $\{0, 0.5, 0.9, 1\}$ & $\{0, 0.5, 0.9, 1\}$ \\
    Critic EMA $\eta$ & 0.995 & 0.995 \\
    Learning rate (actor / critic) & $5{\times}10^{-5}$ / $2{\times}10^{-4}$ & $5{\times}10^{-5}$ / $2{\times}10^{-4}$ \\
    Training steps & 1,000 & 1,000 \\
    \bottomrule
  \end{tabular}
\end{table}

\subsection{Ablation Study}
\label{sec:supp_ablation_setup}

To assess how the sequential MDP and the counterfactual group each contribute to credit assignment, we compare our policy with two variants that decide the whole mask in one shot (\cref{sec:exp_ablation}).
GRPO removes both, and Counterfactual GRPO removes only the sequential MDP.
Both use our architecture, reward, and hyperparameters (\cref{tab:hparams}) without a value function.
% Since our episode samples a group at every step, ours uses about 630 rollouts per update, against 336 for both variants.

\noindent\textbf{GRPO.}
From a single forward pass, the policy predicts a drop probability $\sigma(z_{d,i} - z_{\stopact})$ for each cache entry $(d,i)$, and the mask is sampled from these Bernoulli distributions.
Each group contains three independently sampled masks, and each mask receives the advantage $R(m) - \mathrm{avg}\,R$ over its group.
At inference, the policy drops every cache entry whose logit exceeds that of \stopact.

\noindent\textbf{Counterfactual GRPO.}
The mask is sampled as in GRPO, and each group contains the sampled mask and two counterfactual masks, each with one entry flipped, all generated under the same noise.
Each flipped entry is credited with the resulting reward difference, and inference is the same as in GRPO.

\section{Additional Analysis}
\label{sec:supp_analysis}

\subsection{Masks after a Prompt Switch}
\label{sec:supp_switch}

\begin{figure}[h]
  \centering
  \includegraphics[width=\linewidth]{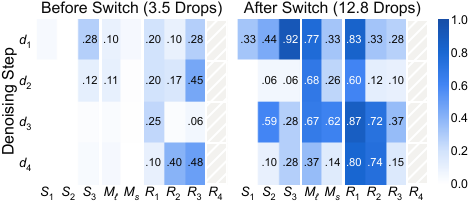}
  \caption{\textbf{Drop rate around a prompt switch} on MemFlow, for each (denoising step, cache frame) pair.
    ``Before Switch'': chunks before the first switch. ``After Switch'': the two chunks after each switch, where the two policies are composed.}
    \vspace{-10pt}
  \label{fig:supp_switch}
\end{figure}

After a switch, the composed policy drops far more long-range context, mostly memory and sink entries at the first and third denoising steps (\cref{fig:supp_switch}).
Memory and sink drops grow by about 12 and 6 times, against 2 times for recent frames, so their share of the drops rises from 23\% before the first switch to over half.
The first and third denoising steps each lose about half of their entries, and the long-term memory frame $M_\ell$ is dropped at each of the first three steps in two thirds or more of the decisions.

\subsection{Masks for Static and Dynamic Prompts within a Video}
\label{sec:supp_multi_motion}

\begin{figure}[t]
  \centering
  \includegraphics[width=\linewidth]{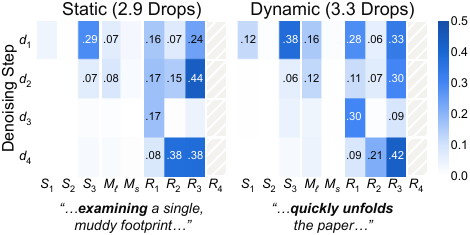}
  \caption{\textbf{Masks for static and dynamic prompts within a video.}
    Drops per decision in the most static and the most dynamic prompt segment , averaged over sequences.
    The two example prompts come from the same sequence.}
    \vspace{-10pt}
  \label{fig:supp_multi_motion}
\end{figure}

In a multi-prompt sequence, the scene stays the same while the motion that the prompt asks for changes from segment to segment.
We therefore compare the most static and the most dynamic prompt segments within each MemFlow sequence, which isolates the effect of the prompt from that of the video, unlike the comparison across videos in \cref{fig:analysis}.
We measure the motion of each segment by its dynamic degree under MemRoPE and average the drops of our policy over the segment, excluding the two chunks after each switch.
In the 97 sequences whose segments differ in motion, the dynamic segment receives 1.5 times as many drops at the first denoising step as the static segment of the same sequence 
% ($p < 10^{-3}$, Wilcoxon signed-rank test)
, with 1.5 and 1.7 times as many sink and memory drops, whereas the recent drops stay the same.
% and the total number of drops changes little (2.9 versus 3.3).
Within the same video, the policy thus shifts its drops toward long-range context when the prompt asks for more motion (\cref{fig:supp_multi_motion}).

\subsection{Ablated Policies}
\label{sec:supp_ablation_results}

\begin{figure}[t]
  \centering
  \includegraphics[width=\linewidth]{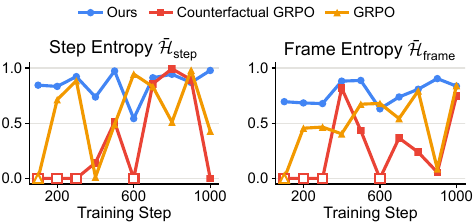}
  \caption{\textbf{Training curves of the ablated policies.}
    Normalized entropy of the drops over denoising steps and over cache frames.
    Open markers indicate that the policy drops nothing.}
    \vspace{-10pt}
  \label{fig:supp_training_curves}
\end{figure}

\noindent\textbf{Training curves.}
Our policy keeps its drops spread over denoising steps and cache frames throughout training, whereas both variants fluctuate widely and at times drop nothing (\cref{fig:supp_training_curves}).
The entropies are computed from the masks decoded on the evaluation prompts during training(\cref{fig:ablation}).

\noindent\textbf{Transfer.}
On Self Forcing, the variants match ours where the policies are trained, whereas on the four other generators ours is the best of the three policies in most metrics other than dynamic degree (\cref{tab:supp_ablation_transfer,tab:supp_ablation_transfer_multi}).
On these generators, ours is the best in 17 of the 24 entries for long video generation, including subject consistency, background consistency, and aesthetic quality on all four, and in 24 of the 32 entries for multi-prompt generation, including both ViCLIP scores on all four.
The tables list all metrics behind \cref{fig:ablation_transfer}(a) and (b).
% For multi-prompt generation, each variant composes its own long-video and multi-prompt policies after each switch, as ours does (\cref{sec:exp_multi}).

\begin{table}[t]
  \centering
  \caption{\textbf{Transfer of the ablated policies} on long video generation (128 MovieGenBench prompts, 60\,s).
    % All three policies are trained on Self Forcing and transfer to each generator without retraining.
    }
  \label{tab:supp_ablation_transfer}
  \footnotesize
  \setlength{\tabcolsep}{4pt}
  \resizebox{\linewidth}{!}{%
  \begin{tabular}{@{}l cccccc@{}}
    \toprule
    Method & Subj. & Bkg. & Mot. & Dyn. & Aes. & Img. \\
    \midrule
    \multicolumn{7}{@{}l}{Self Forcing~\cite{huang2025selfforcing} \textit{(trained)}} \\
    \quad GRPO                   & 96.83 & 96.08 & \textbf{98.37} & 56.56 & 57.60 & \textbf{69.34} \\
    \quad Counterfactual GRPO    & \textbf{96.86} & \textbf{96.12} & 98.36 & 57.03 & \textbf{57.63} & 69.05 \\
    \rowcolor{oursrow}
    \quad Ours                   & \textbf{96.86} & 96.10 & 98.25 & \textbf{59.27} & 57.57 & 69.28 \\
    \midrule
    \multicolumn{7}{@{}l}{CausVid~\cite{yin2025causvid} \textit{(transfer)}} \\
    \quad GRPO                   & 97.01 & 96.39 & \textbf{97.66} & 62.79 & 54.99 & 64.77 \\
    \quad Counterfactual GRPO    & 96.81 & 96.37 & 97.12 & \textbf{65.63} & 55.49 & 64.63 \\
    \rowcolor{oursrow}
    \quad Ours                   & \textbf{97.04} & \textbf{96.40} & 97.40 & 63.57 & \textbf{56.10} & \textbf{65.67} \\
    \midrule
    \multicolumn{7}{@{}l}{Causal Forcing~\cite{zhu2026causalforcing} \textit{(transfer)}} \\
    \quad GRPO                   & 95.32 & 95.11 & 96.75 & 90.49 & 57.13 & \textbf{70.07} \\
    \quad Counterfactual GRPO    & 95.14 & 95.05 & 96.62 & \textbf{90.70} & 56.75 & 69.35 \\
    \rowcolor{oursrow}
    \quad Ours                   & \textbf{95.44} & \textbf{95.18} & \textbf{96.79} & 89.43 & \textbf{57.75} & 69.40 \\
    \midrule
    \multicolumn{7}{@{}l}{RAVEN~\cite{lu2026raven} \textit{(transfer)}} \\
    \quad GRPO                   & 96.24 & 95.58 & 98.36 & 86.02 & 57.09 & \textbf{65.14} \\
    \quad Counterfactual GRPO    & 96.24 & 95.55 & 98.38 & \textbf{86.72} & 57.13 & 65.00 \\
    \rowcolor{oursrow}
    \quad Ours                   & \textbf{96.31} & \textbf{95.61} & \textbf{98.43} & 85.60 & \textbf{57.54} & 65.13 \\
    \midrule
    \multicolumn{7}{@{}l}{RAVEN (CM-GRPO)~\cite{lu2026raven} \textit{(transfer)}} \\
    \quad GRPO                   & 95.82 & 95.26 & 98.12 & 90.39 & 55.99 & 65.88 \\
    \quad Counterfactual GRPO    & 95.82 & 95.24 & 98.12 & \textbf{90.44} & 55.84 & 65.81 \\
    \rowcolor{oursrow}
    \quad Ours                   & \textbf{95.95} & \textbf{95.33} & \textbf{98.22} & 88.20 & \textbf{56.61} & \textbf{65.95} \\
    \bottomrule
  \end{tabular}}
\end{table}

\begin{table}[t]
  \centering
  \caption{\textbf{Transfer of the ablated policies} on multi-prompt generation (100 six-prompt sequences of MemFlow~\cite{ji2025memflow}).
    % All three policies are trained on Self Forcing and transfer to each generator without retraining.
    All/Post: ViCLIP over all six segments/the five segments after a switch. 
    }
  \label{tab:supp_ablation_transfer_multi}
  \footnotesize
  \setlength{\tabcolsep}{4pt}
  \resizebox{\linewidth}{!}{%
  \begin{tabular}{@{}l cc cccccc@{}}
    \toprule
    & \multicolumn{2}{c}{ViCLIP} & \multicolumn{6}{c}{VBench} \\
    \cmidrule(lr){2-3}\cmidrule(l){4-9}
    Method & All & Post & Subj. & Bkg. & Mot. & Dyn. & Aes. & Img. \\
    \midrule
    \multicolumn{9}{@{}l}{Self Forcing~\cite{huang2025selfforcing} \textit{(trained)}} \\
    \quad GRPO                   & 24.22 & 23.80 & 97.47 & \textbf{96.38} & \textbf{98.98} & 41.97 & 60.36 & \textbf{73.91} \\
    \quad Counterfactual GRPO    & 24.52 & 24.15 & \textbf{97.50} & 96.37 & 98.94 & 42.70 & \textbf{60.66} & 73.84 \\
    \rowcolor{oursrow}
    \quad Ours                   & \textbf{24.56} & \textbf{24.19} & 97.46 & 96.32 & 98.95 & \textbf{44.00} & 60.52 & 73.82 \\
    \midrule
    \multicolumn{9}{@{}l}{CausVid~\cite{yin2025causvid} \textit{(transfer)}} \\
    \quad GRPO                   & 21.79 & 21.08 & \textbf{97.64} & \textbf{96.64} & \textbf{98.35} & 44.37 & \textbf{59.20} & \textbf{71.87} \\
    \quad Counterfactual GRPO    & 22.09 & 21.43 & 97.61 & \textbf{96.64} & 98.29 & 46.97 & 58.99 & 71.60 \\
    \rowcolor{oursrow}
    \quad Ours                   & \textbf{22.58} & \textbf{22.00} & 97.41 & 96.50 & 98.33 & \textbf{47.03} & 59.05 & 71.58 \\
    \midrule
    \multicolumn{9}{@{}l}{Causal Forcing~\cite{zhu2026causalforcing} \textit{(transfer)}} \\
    \quad GRPO                   & 25.13 & 24.71 & 95.24 & 94.93 & 97.70 & 82.03 & 59.34 & 73.05 \\
    \quad Counterfactual GRPO    & 24.90 & 24.44 & 95.12 & 94.89 & 97.61 & \textbf{82.73} & 59.14 & 72.78 \\
    \rowcolor{oursrow}
    \quad Ours                   & \textbf{26.13} & \textbf{25.91} & \textbf{95.45} & \textbf{95.05} & \textbf{97.90} & 80.80 & \textbf{60.49} & \textbf{73.63} \\
    \midrule
    \multicolumn{9}{@{}l}{RAVEN~\cite{lu2026raven} \textit{(transfer)}} \\
    \quad GRPO                   & 25.98 & 25.75 & 95.26 & 94.95 & 98.67 & 85.90 & 58.61 & 67.52 \\
    \quad Counterfactual GRPO    & 25.89 & 25.64 & 95.25 & 94.94 & 98.64 & \textbf{86.77} & 58.59 & 67.34 \\
    \rowcolor{oursrow}
    \quad Ours                   & \textbf{26.34} & \textbf{26.20} & \textbf{95.41} & \textbf{95.02} & \textbf{98.69} & 84.00 & \textbf{59.66} & \textbf{67.71} \\
    \midrule
    \multicolumn{9}{@{}l}{RAVEN (CM-GRPO)~\cite{lu2026raven} \textit{(transfer)}} \\
    \quad GRPO                   & 25.66 & 25.25 & 94.57 & 94.56 & 98.36 & 91.33 & 56.93 & 68.88 \\
    \quad Counterfactual GRPO    & 25.45 & 25.01 & 94.54 & 94.56 & 98.29 & \textbf{91.47} & 56.75 & 68.52 \\
    \rowcolor{oursrow}
    \quad Ours                   & \textbf{26.37} & \textbf{26.12} & \textbf{94.69} & \textbf{94.64} & \textbf{98.48} & 89.17 & \textbf{58.27} & \textbf{68.97} \\
    \bottomrule
  \end{tabular}}
\end{table}

\section{Additional Qualitative Results}
\label{sec:supp_qual}

\begin{figure*}[p]
  \centering
  \includegraphics[width=\linewidth,height=0.93\textheight,keepaspectratio]{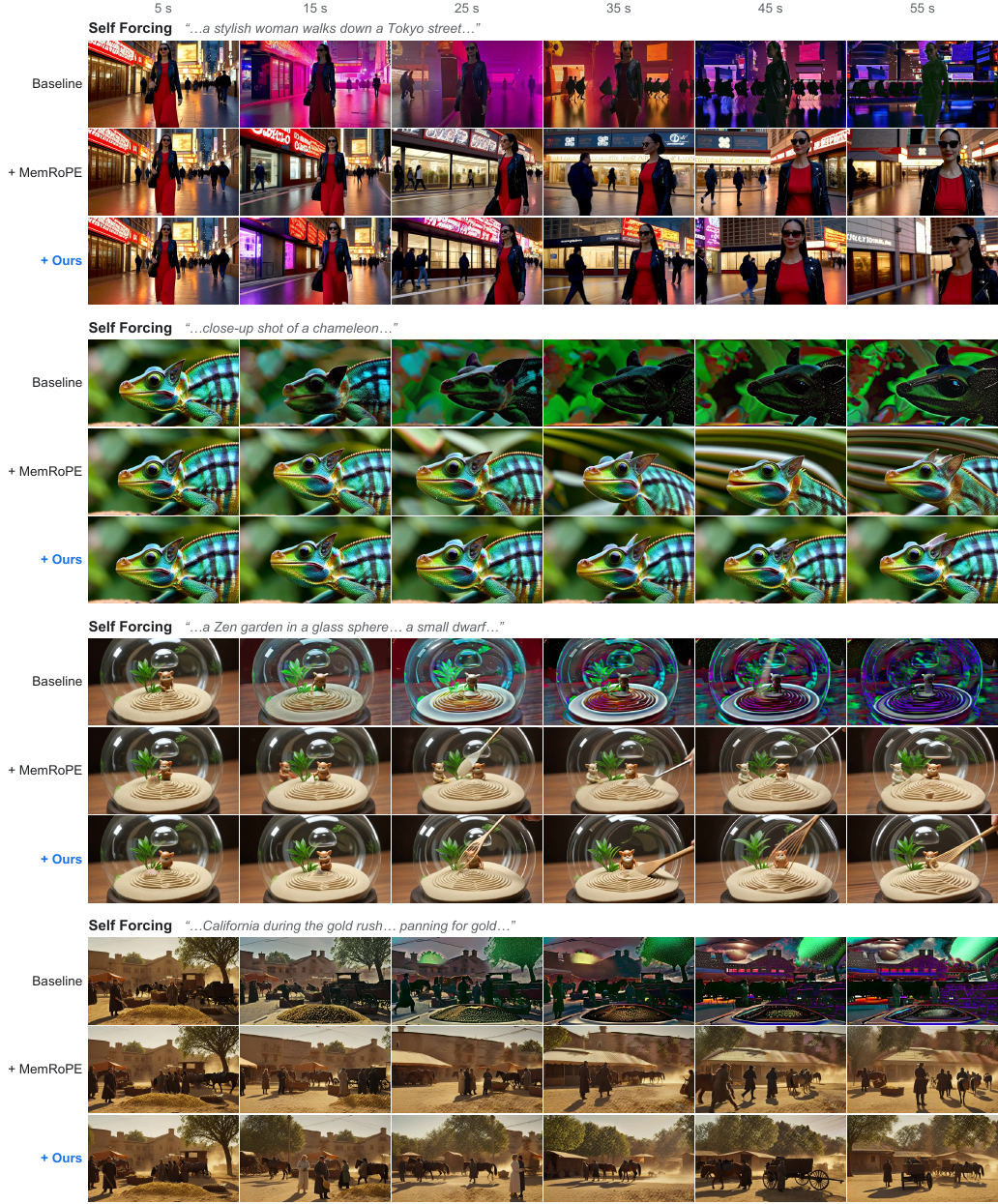}
  \caption{\textbf{Long video generation with Self Forcing.} Frames at 5, 15, \dots, 55\,s. Baseline is the generator without MemRoPE.}
  \label{fig:supp_long_1}
\end{figure*}

\begin{figure*}[p]
  \centering
  \includegraphics[width=\linewidth,height=0.93\textheight,keepaspectratio]{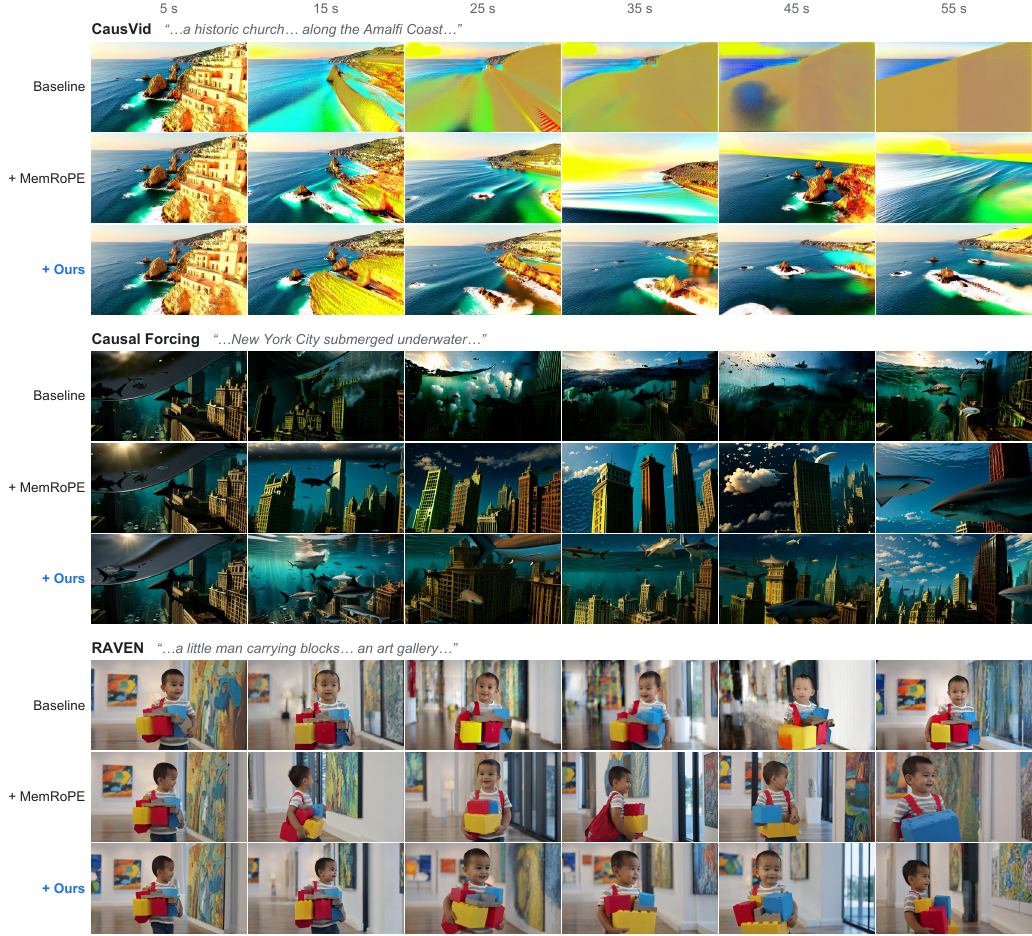}
  \caption{\textbf{Long video generation, transfer to other generators.} The policy trained on Self Forcing is applied without retraining. Frames at 5, 15, \dots, 55\,s.}
  \label{fig:supp_long_2}
\end{figure*}

\begin{figure*}[p]
  \centering
  \includegraphics[width=\linewidth,height=0.93\textheight,keepaspectratio]{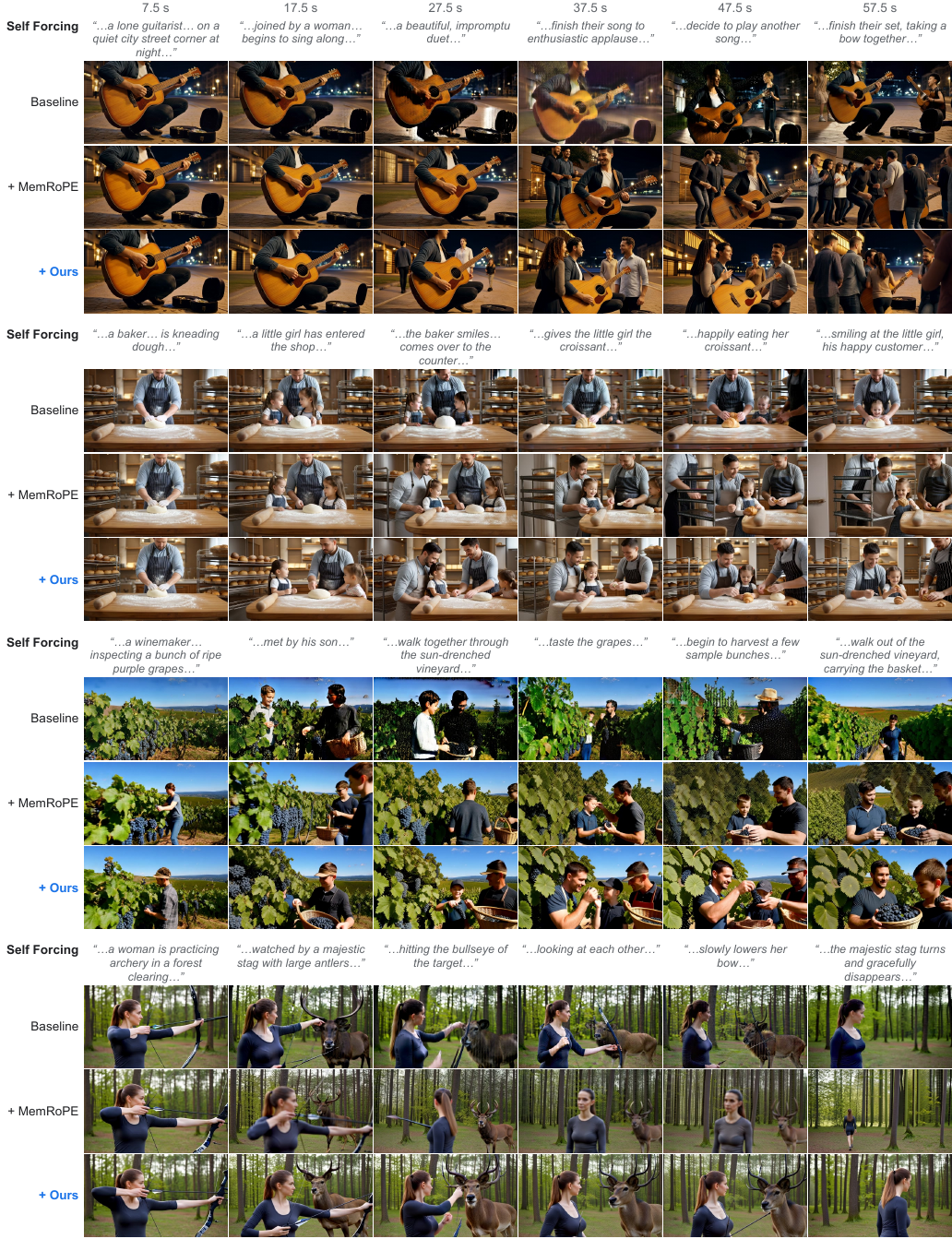}
  \caption{\textbf{Multi-prompt generation with Self Forcing.} One frame 7.5\,s into each of the six prompt segments, with an excerpt of its prompt above. Baseline is the generator without MemRoPE.}
  \label{fig:supp_multi_1}
\end{figure*}

\begin{figure*}[p]
  \centering
  \includegraphics[width=\linewidth,height=0.93\textheight,keepaspectratio]{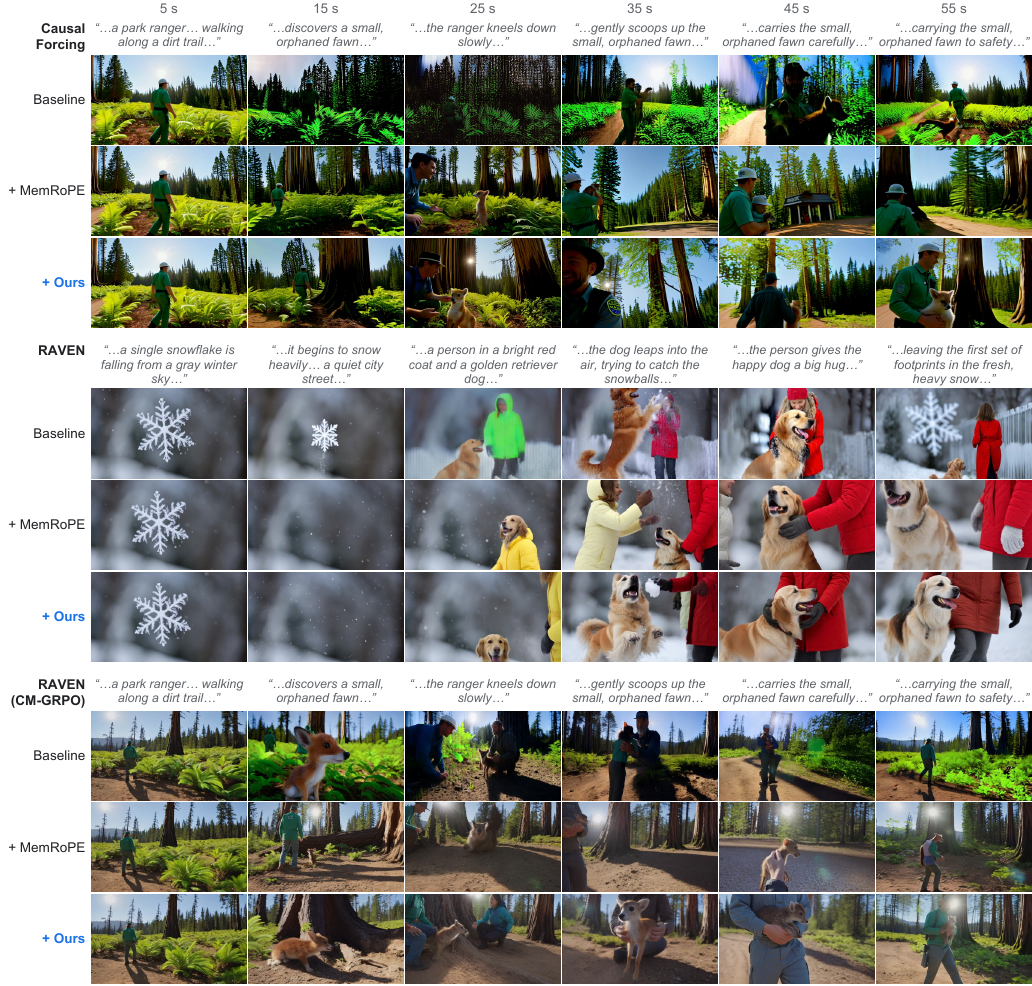}
  \caption{\textbf{Multi-prompt generation, transfer to other generators.} The policies trained on Self Forcing are applied without retraining. One frame 5\,s into each of the six prompt segments.}
  \label{fig:supp_multi_2}
\end{figure*}

The supplementary video shows long videos and multi-prompt sequences generated by the original generator (Baseline), with MemRoPE, and with our policy on top of MemRoPE.
\Cref{fig:supp_long_1,fig:supp_long_2} show long videos with one frame every 10\,s, and \cref{fig:supp_multi_1,fig:supp_multi_2} show multi-prompt sequences with one frame per prompt segment.
For multi-prompt generation, all methods recache the most recent frames at each prompt switch~\cite{yang2025longlive}.
The policies are trained only on Self Forcing and applied to the other generators without retraining.

% Contact sheets of supplementary-video examples (PyMuPDF layout, vector text, JPEG frames at 416x240).

% WARNING: do not forget to delete the supplementary pages from your submission 
% \input{sec/X_suppl}

\end{document}